\pdfoutput=1
\documentclass[11pt]{article}

\usepackage[final]{acl}

\usepackage{times}
\usepackage{latexsym}
\usepackage[T1]{fontenc}
\usepackage[utf8]{inputenc}
\usepackage{microtype}
\usepackage{inconsolata}
\usepackage{algorithm}
\usepackage{algpseudocode}
\usepackage{multirow}
\usepackage{enumitem}
\usepackage{amsmath,amsfonts,bm}

\usepackage{graphicx}
\usepackage{url}
\usepackage{booktabs,colortbl}

\usepackage{tabularx}
\usepackage[table]{xcolor}
\definecolor{lastrow}{HTML}{EFE9F6}
\definecolor{biscuit}{HTML}{F0EBF8}
\definecolor{morow}{HTML}{F1F3F5}

\newcommand{\good}[1]{\textcolor{green!50!black}{\scriptsize\,#1}}
\newcommand{\bad}[1]{\textcolor{red!75!black}{\scriptsize\,#1}}
\newcommand{\neu}[1]{\textcolor{gray}{\scriptsize\,#1}}
\newcommand{\method}{BISCUIT}

\usepackage[breakable]{tcolorbox}
\tcbuselibrary{listings}

\newtcblisting{promptbox}[1]{%
  listing only,
  listing options={basicstyle=\small\ttfamily,
    breaklines=true, columns=fullflexible,
    breakindent=0pt, breakautoindent=false},
  colback=biscuitMain!8,
  colframe=biscuitMain!40,
  colbacktitle=biscuitMain!65,
  coltitle=white,
  fonttitle=\bfseries\small,
  title={#1},
  breakable,
  sharp corners,
  boxrule=0.5pt,
  left=6pt, right=6pt, top=4pt, bottom=4pt
}

\definecolor{csDialogue}{HTML}{F5F5F5}
\definecolor{csAnswer}{HTML}{EDF4FC}
\definecolor{csModify}{HTML}{FFF8E7}

\newtcolorbox{dialoguebox}[1]{%
  colback=csDialogue,
  colframe=black!25,
  fonttitle=\bfseries\small,
  title={#1},
  breakable,
  sharp corners,
  boxrule=0.4pt,
  left=6pt, right=6pt, top=4pt, bottom=4pt
}

\newtcolorbox{answerbox}[1]{%
  colback=csAnswer,
  colframe=black!20,
  fonttitle=\bfseries\small,
  title={#1},
  breakable,
  sharp corners,
  boxrule=0.4pt,
  left=6pt, right=6pt, top=4pt, bottom=4pt
}

\newtcolorbox{modifybox}[1]{%
  colback=csModify,
  colframe=black!25,
  fonttitle=\bfseries\small,
  title={#1},
  breakable,
  sharp corners,
  boxrule=0.4pt,
  left=6pt, right=6pt, top=4pt, bottom=4pt
}

\newcolumntype{Y}{>{\raggedleft\arraybackslash}X}

\definecolor{biscuitMain}{HTML}{5E3C99}
\definecolor{baseGray}{HTML}{8C8C8C}
\definecolor{bmWB}{HTML}{D08C93}
\definecolor{bmHB}{HTML}{9682B5}
\definecolor{bmPLaw}{HTML}{6F93C2}
\definecolor{bmPRBF}{HTML}{E3BE4F}
\definecolor{bmPRBL}{HTML}{5DB5A8}

\title{Breaking the Rubric Ceiling: BiLevel Solution-Rubric Co-Evolution for Non-Verifiable Tasks}

\author{
  Jingcheng Liang\textsuperscript{1} \enspace
  Seungyeon Jwa\textsuperscript{1,2} \enspace
  Zhecheng Sheng\textsuperscript{1} \enspace
  Shuyu Gan\textsuperscript{1} \enspace
  Dongyeop Kang\textsuperscript{1} \\[4pt]
  \textsuperscript{1}University of Minnesota \quad
  \textsuperscript{2}Seoul National University \\
  \texttt{\{lian0190, dongyeop\}@umn.edu} \\[2pt]
  \raisebox{-0.3\height}{\includegraphics[height=1.3em]{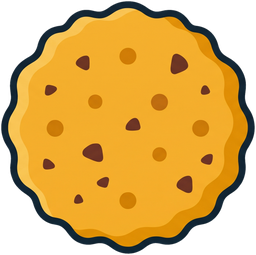}}\hspace{0.35em}%
  \href{https://minnesotanlp.github.io/biscuit/}{\texttt{BISCUIT Project Page}}
}

\begin{document}

\maketitle

\begin{abstract}
LLM-driven evolutionary search has achieved substantial progress on open-ended tasks with computable objectives. For non-verifiable open-ended tasks, however, solution quality cannot be measured directly, motivating the use of natural-language rubrics for evaluation. Defining an adequate rubric before search begins is difficult, as task descriptions may leave important quality dimensions unspecified. Even an initially useful rubric may lose discriminative power as the population improves: candidates can satisfy its criteria similarly well while still differing meaningfully in quality, a problem we refer to as the \emph{rubric ceiling}. We introduce BISCUIT, a bilevel framework that co-evolves candidate solutions and their evaluation rubric. The search optimizes solutions under the current rubric. At fixed intervals, a proposer analyzes patterns in the scored population to locate criteria that have become uninformative, and an independent judge screens proposed modifications against external domain references, adopting revisions that maintain or improve rubric quality. The revised rubric then guides the next phase of search. We evaluate BISCUIT on 60 tasks from five benchmarks spanning professional writing, healthcare, legal practice, and financial analysis. Across two backbone models, BISCUIT achieves the highest average official score, outperforming the strongest evolutionary baseline by 3.4 and 3.1 points. The advantage persists at equal budget.
\end{abstract}

\section{Introduction}
\label{sec:intro}

In open-ended optimization and discovery, the best solution is not known in advance, nor is there a reliable path to finding it~\citep{mang2025frontiercs,yuksekgonul2026learning,lehman2011abandoning}. In these settings, one-shot LLM generation cannot learn from earlier attempts. Iterative search instead allows promising candidates to be preserved and partial improvements to accumulate. Recent systems such as FunSearch~\citep{romeraparedes2024funsearch} and AlphaEvolve~\citep{novikov2025alphaevolve} instantiate this idea by placing an LLM inside a population-based evolutionary loop: at each iteration, they select parents from a population of previously evaluated candidates, prompt the LLM to generate variants, score the offspring, and retain promising candidates for subsequent rounds. This approach has sustained improvement over long search horizons in mathematical discovery, algorithm engineering, and systems optimization~\citep{georgiev2025mathematical,imajuku2025ale,ouyang2025kernelbench}.

\begin{figure}[t]
  \centering
  \includegraphics[width=\columnwidth]{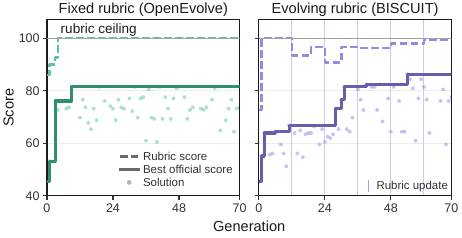}
\caption{\emph{The rubric ceiling.} Under a fixed rubric (left), candidates quickly saturate the rubric score, and the best official score plateaus despite continued search. BISCUIT (right) evolves the rubric during search. Example from HealthBench \texttt{47c18c3f}.}
\label{fig:teaser}
\end{figure}

In these applications, a computable objective, such as the sum of radii in circle packing~\citep{georgiev2025mathematical}, lets the search compare candidates directly and reliably. Many open-ended tasks offer no such objective: the quality of professional legal and financial advice~\citep{akyurek2025prbench,shi2026plawbench}, medical guidance~\citep{arora2025healthbench}, creative writing~\citep{wu2025writingbench,paech2025creativewriting}, or insights drawn from data~\citep{gan2025scaling} cannot be verified by computation. Such non-verifiable tasks are instead commonly evaluated with natural-language rubrics, against which an LLM judge scores each response~\citep{ye2023flask,kim2023prometheus,gunjal2025rubrics}, and recent expert benchmarks grade them with task-specific rubrics written by domain professionals~\citep{arora2025healthbench,akyurek2025prbench,shi2026plawbench}. A rubric thus becomes the natural evaluator for evolutionary search on non-verifiable tasks.

However, using a fixed rubric to guide solution evolution presents two difficulties. First, a rubric must be written before search begins, yet the task description alone seldom comprehensively specifies the dimensions that distinguish a good response from a mediocre one and important aspects of quality may be left out or stated too loosely~\citep{xu2023critical}. Second, even criteria that are useful early on can lose their discriminative power as the solution population improves. When most candidates already satisfy a criterion, it no longer helps the search tell them apart~\citep{ding2026evorubrics}. We refer to this as the \emph{rubric ceiling} (Figure~\ref{fig:teaser}). 

Recent work adapts rubrics during reinforcement learning~\citep{kim2025mpo,shao2026drtulu,ding2026evorubrics,wang2026dynamicrubric} and skill optimization~\citep{chen2026decoevo}, refining criteria across many prompts using generated responses and evaluation feedback. Evolutionary search on a single task accumulates a different kind of evidence: as candidates are evaluated under the same rubric, patterns in their evaluation can reveal criteria that have become uninformative or misleading. This raises the question at the heart of this paper: can the evidence accumulated during search expose the limits of the rubric that guides it, and can revising the rubric at those limits let the search push further?

We present BISCUIT, a bilevel framework that addresses this question by co-evolving solutions and their evaluation rubric (Figure~\ref{fig:method}). An evolutionary search generates and improves candidate solutions, with the rubric serving as the evaluation function. At fixed intervals, the search pauses to evolve the rubric. A proposer analyzes scoring patterns in the population to propose targeted rubric modifications, and an independent judge screens each modification against external knowledge, adopting only those that maintain or improve rubric quality. The revised rubric then guides the next phase of solution search, and the cycle repeats. We evaluate BISCUIT across five benchmarks spanning professional writing, healthcare, legal practice, and financial analysis. Across two backbone models, BISCUIT achieves the highest average official score on both metrics, improving over the strongest baseline by 3.4 points (DeepSeek-V4.1-Flash) and 3.1 points (GPT-OSS-120B) on top-ranked answers. When truncated to the same token budget as the fixed-rubric baseline, the advantage persists (+4.0 and +2.7), confirming that the gains stem from rubric co-evolution rather than additional compute.

Our contributions are threefold: \textit{(i)} We characterize the rubric ceiling in LLM-driven evolutionary search: as candidates improve under a fixed rubric, scoring ties accumulate and the rubric loses the discriminative power needed to guide further search. \textit{(ii)} We propose BISCUIT, a framework that co-evolves solutions and their evaluation rubric through a propose-judge loop informed by scoring patterns in the search history and external domain references. \textit{(iii)} On 60 tasks from five expert-graded benchmarks across two backbone models, BISCUIT achieves the highest average official score, with gains persisting under budget-matched comparison.
\section{Related Work}
\label{sec:related}

\paragraph{LLM-Driven Evolutionary Search.}
FunSearch and AlphaEvolve demonstrated that LLM-driven population-based search can sustain improvement over long horizons in mathematical discovery and algorithm engineering~\citep{romeraparedes2024funsearch,novikov2025alphaevolve}. The open-source OpenEvolve reimplementation~\citep{sharma2025openevolve} provides the search backend we build on, combining island-based MAP-Elites with inter-island migration. EvoDuet extends OpenEvolve by co-evolving web-retrieval queries alongside solutions, using retrieved documents to guide candidate generation~\citep{lee2026evoduet}. Subsequent work improves how candidates are selected and varied: ShinkaEvolve introduces weighted parent sampling and adaptive model selection~\citep{lange2025shinkaevolve}, GEPA adds natural-language reflection with Pareto-based selection~\citep{agrawal2026gepa}, AdaEvolve adapts exploration and resource allocation using improvement history~\citep{cemri2026adaevolve}, and EvoX jointly evolves candidates and search strategies~\citep{liu2026evox}. Other directions include learning-based variation
operators~\citep{wang2025thetaevolve,lee2026evolutionfinetuning},
autonomous coding agents~\citep{chen2026avo,qu2026coral}, structured parallel
search~\citep{ye2026structuredscaling}, and reusing search experience to guide subsequent
proposals~\citep{liu2024eoh,jiang2026deltaevolve,ye2024reevo,chen2026hifoprompt,kiet2026backtobeginning}.

\paragraph{Evolving Evaluation Criteria.}
Rubric-based evaluation methods ground LLM judgments in explicit criteria (Appendix~\ref{app:additional_related_work}). We build on this paradigm but evolve the rubric during search.
Recent methods adapt rubrics during training. MPO uses a meta-reward model to refine the reward model's evaluation rubric as policy training progresses~\citep{kim2025mpo}; DR Tulu's RLER adds and prunes rubric criteria from current rollouts and search traces~\citep{shao2026drtulu}; RLCER and EvoLM jointly improve rubric-generation and policy capabilities within shared models~\citep{sheng2026rlcer,li2026evolm}; DynamicRubric and EvoRubrics couple learnable rubric generators with policy optimization~\citep{wang2026dynamicrubric,ding2026evorubrics}; GenRubric uses reinforcement learning to train rubric generators through cross-rubric consistency signals~\citep{chen2026genrubric}. These methods refine rubrics across many prompts during training, using gradient-based updates. A separate line of work co-evolves evaluation alongside solvers without training. SAFE maintains co-evolving populations of candidate solutions and objective functions~\citep{sipper2019safe}. DecoEvo co-evolves solver and rubric-generator skills under separate update objectives~\citep{chen2026decoevo}. Double Ratchet co-evolves agent skills and evaluator expressions, using sparse anchors and unlabeled-output consensus to validate evaluators~\citep{zhang2026whogradesthegrader}. Janus co-evolves programs and executable proxy evaluators, using proxies only to prioritize candidates for real evaluation~\citep{liu2026janus}. \citet{jwa-etal-2026-becoming} show that LLM evaluators can improve at test time by accumulating evaluation insights from challenging cases. While these methods rely on training signals, external anchors, or cross-task data to guide rubric updates, BISCUIT derives its revision signal from rubric scoring patterns within the evolutionary search history and refines the rubric through a propose-judge loop. The revised rubric in turn guides subsequent solution evolution, allowing the rubric to co-evolve with the solution population.

\section{Methodology}

\subsection{Preliminaries}
\label{sec:preliminaries}

Given a task $q$, a candidate solution space $\mathcal{X}_q$, and an initial rubric $R_0$, we consider an iterative search that generates candidates $x_1,x_2,\ldots$ and returns a final solution $\hat{x}$. Let $U_q:\mathcal{X}_q\rightarrow\mathbb{R}$ denote task-dependent solution quality, which is not directly accessible during search. The search objective is
\begin{equation}
    \max U_q(\hat{x}).
\end{equation}
During search, candidates are assessed by a rubric-conditioned evaluator $E$:
\begin{equation}
    (s_t,f_t)=E\bigl(q,x_t;R_{k(t)}\bigr),
\end{equation}
where $s_t$ and $f_t$ denote the score and feedback for candidate $x_t$ under rubric version $R_{k(t)}$.

For each candidate, we record its parent $x_t^{\mathrm{par}}$, the candidate $x_t$, and its assessment, yielding the search history
\begin{equation}
    \mathcal{H}_t=
    \left\{
        \bigl(x_i^{\mathrm{par}},x_i,R_{k(i)},s_i,f_i\bigr)
    \right\}_{i=1}^{t}.
\end{equation}
The search maintains a population $\mathcal{P}_t$ of retained
candidates at step $t$.

\subsection{Bilevel Coevolution Framework}
\label{sec:bilevel_framework}

\begin{figure*}[t]
\centering
\includegraphics[width=\textwidth]{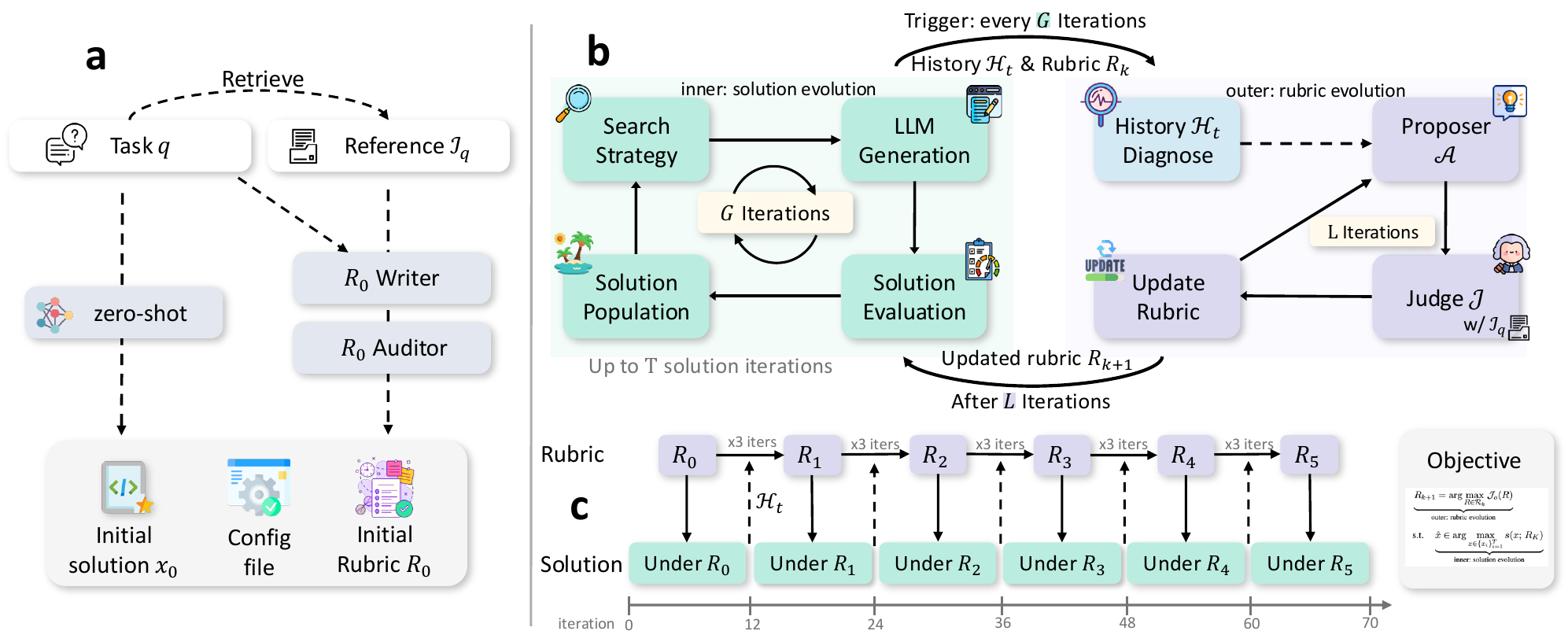}
\caption{\textbf{Overview of \method{}.}
\textbf{(a)}~Search set up.
\textbf{(b)}~Bilevel framework: inner solution evolution and outer
rubric evolution.
\textbf{(c)}~Execution timeline for a single task.}
\label{fig:method}
\end{figure*}

BISCUIT alternates between two phases: solution evolution
under a fixed rubric $R_k$, and rubric evolution that produces
$R_{k+1}$ before the next phase of search
(Figure~\ref{fig:method}). Solution evolution generates
candidates, scores them via $E(q, x_t; R_k)$, and updates the
population $\mathcal{P}_t$ and search history $\mathcal{H}_t$.
Rubric evolution draws on $\mathcal{H}_t$ to diagnose where
$R_k$ has become uninformative, and revises it so that
subsequent search can continue to improve. The bilevel structure is cast as:
\begin{equation}
\begin{split}
& \underbrace{R_{k+1} = \arg\max_{R \in \mathcal{R}_k} \mathcal{J}_o(R)}_{\text{outer: rubric evolution}} \\[6pt]
& \text{s.t.} \quad \underbrace{\hat{x} \in \arg\max_{x \in \{x_i\}_{i=1}^{T}} s(x;\, R_K)}_{\text{inner: solution evolution}}
\end{split}
\label{eq:bilevel}
\end{equation}
where $\mathcal{R}_k$ is the set of candidate rubrics obtained by applying subsets of modifications proposed by $\mathcal{A}(q, R_k, \mathcal{H}_{t_k})$ to $R_k$, and $\mathcal{J}_o(R) \in [0, 100]$ is the overall quality score assigned by an independent judge informed by external domain references $\mathcal{I}_q$ for task $q$ (\S\ref{sec:rubric_evolution}). The two levels are coupled
through $R_k$ and $\mathcal{H}_{t_k}$: solution search
evaluates candidates under $R_k$, and rubric evolution uses
$\mathcal{H}_{t_k}$ to identify where $R_k$ needs revision.

Rubric evolution is triggered every $G$ generations. Before solution evolution resumes, candidates in $\mathcal{P}_t$ are re-evaluated under $R_{k+1}$. The final top-1 and top-10 are
selected from the full search history ranked under $R_K$. The full procedure is given in Algorithm~\ref{alg:biscuit}.

\subsection{Solution Evolution}
\label{sec:solution_evolution}

We build on the OpenEvolve search backend~\citep{sharma2025openevolve,liu2026skydiscover}, which combines island-based MAP-Elites with inter-island migration. The rubric $R_k$ remains fixed throughout each solution-evolution phase.

\paragraph{Rubric-conditioned evaluation.}
Each rubric $R_k = \{(c_{k,j}, w_{k,j})\}_{j=1}^{m_k}$ contains $m_k$ criteria, where $c_{k,j}$ specifies a criterion together with its assessment guidance, and $w_{k,j} \in [-10,10] \setminus \{0\}$ is its weight. A positive weight indicates a desired quality and a negative weight indicates an error to penalize. The evaluator $E$ returns $e_{k,j}(x_t \mid q) \in \{0,1\}$ with a supporting explanation, where $e_{k,j}=1$ means the desired outcome: a positive criterion is satisfied, or a penalty criterion is not triggered. The aggregate score is
\begin{equation}
    s_t = 100 \cdot
    \frac{\sum_{j=1}^{m_k}
        |w_{k,j}|\,e_{k,j}(x_t \mid q)}
         {\sum_{j=1}^{m_k} |w_{k,j}|} \in [0, 100].
\end{equation}
The per-criterion verdicts and explanations constitute the feedback $f_t$.

\paragraph{Candidate generation.}
At each iteration a parent $x^{\mathrm{par}}_t$ is selected from $\mathcal{P}_{t-1}$, and the generator $\mathcal{G}$ produces a revision conditioned on the parent, up to five context candidates $\mathcal{C}_t$ from the parent's island (including the island's best and candidates from neighbouring MAP-Elites cells), and a disclosure summary $\phi(R_k, f_{<t})$ consisting of the question headings, the parent's total rubric score, and, for each question, the number of requirements met and errors triggered by the parent:
\begin{equation}
    x_t \sim
    \mathcal{G}\bigl(\cdot \mid q,\, x^{\mathrm{par}}_t,\, \phi(R_k, f_{<t}),\, \mathcal{C}_t\bigr).
\end{equation}
The generator sees the question headings and the total rubric scores and per-question completion counts of the parent and context candidates. The rubric's detailed requirements influence generation only through selection pressure on the population. This limited disclosure is intended to reduce convergence to rubric-specific phrasing (\S\ref{sec:ablation}). All parent--offspring records are retained in $\mathcal{H}_t$ regardless of whether the candidate enters the population.

\subsection{Rubric Evolution}
\label{sec:rubric_evolution}

\paragraph{Initial rubric.}
The initial rubric $R_0$ is generated from the task description $q$ and external domain references $\mathcal{I}_q$, without access to any solutions.

\paragraph{Proposer.}
At each rubric-evolution phase, the proposer $\mathcal{A}$ analyzes how candidates in $\mathcal{H}_{t_k}$ score across criteria of $R_k$ to identify diagnostic patterns that signal where the rubric may need revision. These include criteria on which top candidates receive identical scores, criteria that the entire population satisfies or fails, and criteria whose verdicts fluctuate across similar candidates (the full set of seven pattern types is given in Appendix~\ref{app:method_details}). Given these patterns, selected candidates from $\mathcal{H}_{t_k}$, and a record of modifications adopted in previous phases, $\mathcal{A}$ proposes a set of modifications $\Delta = \{\delta_1, \ldots, \delta_n\}$ with $n \leq 8$. Each $\delta_j$ applies one of six operations to one or two criteria of $R_k$: \textsc{add}, \textsc{rewrite}, \textsc{reweight}, \textsc{delete}, \textsc{split}, or \textsc{merge}. The total number of criteria is capped at $m_k \leq 30$. During rubric evolution, the proposer does not access $\mathcal{I}_q$ directly. Besides the search history, it receives the judge's critique of the main problems in $R_k$, which the judge writes with $\mathcal{I}_q$.

\paragraph{Judge.}
A judge $\mathcal{J}$ evaluates proposed modifications using external domain references $\mathcal{I}_q$, which consist of official rubrics from related tasks in the same benchmark and domain passages retrieved for $q$ (ablated in \S\ref{sec:ablation}). $\mathcal{J}$ scores each modification $\delta_j$ applied to $R_k$ individually, assessing the resulting rubric on validity, specificity, and coverage, and assigning an overall score $\mathcal{J}_o(R_k \oplus \delta_j) \in [0, 100]$. A modification is accepted if
\begin{equation}
    \mathcal{J}_o(R_k \oplus \delta_j) \;\geq\; \mathcal{J}_o(R_k).
    \label{eq:accept}
\end{equation}
Accepted modifications are then combined. When multiple are accepted, the judge selects the highest-scoring combination (Appendix~\ref{app:method_details}).

\paragraph{Iteration and selection.}
Each rubric-evolution phase iterates the propose--judge cycle up to $L$ times, with each round operating on the updated working rubric. The phase returns the highest-scoring result as $R_{k+1}$, retaining $R_k$ when no round improves it.

\section{Experiments}
\label{sec:experiments}

We evaluate BISCUIT along different dimensions: whether co-evolution improves solution quality (\S\ref{sec:main}), whether the rubrics themselves improve (\S\ref{sec:rubric-quality}), where the gains come from (\S\ref{sec:sel-gen}), whether gains persist under cost control (\S\ref{sec:cost}), which components contribute and further analysis of the method (\S\ref{sec:ablation}).

\begin{table*}[t]
\centering

\begingroup
\footnotesize

\setlength{\tabcolsep}{0.5pt}

\renewcommand{\arraystretch}{1.0}

\begin{tabularx}{\linewidth}{
    @{}
    l
    *{12}{Y}
    @{}
}
\toprule

& \multicolumn{2}{c}{\textbf{WritingBench}}
& \multicolumn{2}{c}{\textbf{HealthBench}}
& \multicolumn{2}{c}{\textbf{PLawBench}}
& \multicolumn{2}{c}{\textbf{PRBench-F}}
& \multicolumn{2}{c}{\textbf{PRBench-L}}
& \multicolumn{2}{c}{\textbf{Average}}
\\

\cmidrule(lr){2-3}
\cmidrule(lr){4-5}
\cmidrule(lr){6-7}
\cmidrule(lr){8-9}
\cmidrule(lr){10-11}
\cmidrule(lr){12-13}

Method
& {\scriptsize Avg.@1}
& {\scriptsize Avg.@10}
& {\scriptsize Avg.@1}
& {\scriptsize Avg.@10}
& {\scriptsize Avg.@1}
& {\scriptsize Avg.@10}
& {\scriptsize Avg.@1}
& {\scriptsize Avg.@10}
& {\scriptsize Avg.@1}
& {\scriptsize Avg.@10}
& {\scriptsize Avg.@1}
& {\scriptsize Avg.@10}
\\

\midrule

\rowcolor{morow}
\multicolumn{13}{@{}l@{}}{
    \textit{Model:} \texttt{DeepSeek-V4.1-Flash}
}
\\

One-shot
& 77.8 & --
& 46.7 & --
& 66.1 & --
& 53.0 & --
& 53.3 & --
& 59.4 & --
\\

Best-of-N
& 81.0 & 80.6
& 60.6 & 56.7
& 70.0 & 74.3
& 54.3 & 55.8
& 58.8 & 58.7
& 64.9 & 65.2
\\

Best-of-N (+refs)
& 81.8 & 82.8
& 57.2 & 63.7
& 76.8 & 73.8
& 53.2 & 56.8
& \textbf{67.8} & 65.0
& 67.4 & 68.4
\\

OpenEvolve
& 82.3 & \underline{83.8}
& 65.3 & 64.9
& 73.4 & 75.0
& 57.8 & \underline{59.1}
& 61.8 & 64.0
& 68.1 & \underline{69.4}
\\

EvoX
& \underline{83.2} & 83.5
& 67.1 & \underline{66.3}
& 72.7 & 74.9
& \underline{58.3} & 57.8
& 64.0 & 62.7
& 69.1 & 69.0
\\

GEPA
& 81.2 & 83.1
& 65.1 & 66.0
& 74.3 & 74.3
& 56.3 & 58.1
& 60.6 & 62.1
& 67.5 & 68.7
\\

AdaEvolve
& 82.7 & 82.9
& \underline{69.1} & 64.0
& \underline{78.5} & \underline{76.7}
& 54.2 & 57.2
& 63.8 & \underline{65.2}
& \underline{69.7} & 69.2
\\

\rowcolor{lastrow}
\textbf{BISCUIT}
& \textbf{85.8} & \textbf{85.3}
& \textbf{69.9} & \textbf{68.5}
& \textbf{78.9} & \textbf{77.3}
& \textbf{63.4} & \textbf{62.4}
& \underline{67.2} & \textbf{66.2}
& \textbf{73.1} & \textbf{71.9}
\\

\midrule

\rowcolor{morow}
\multicolumn{13}{@{}l@{}}{
    \textit{Model:} \texttt{GPT-OSS-120B}
}
\\

One-shot
& 77.4 & --
& 55.6 & --
& 35.1 & --
& 51.0 & --
& 46.9 & --
& 53.2 & --
\\

Best-of-N
& \underline{79.8} & \underline{80.0}
& 60.0 & 58.5
& 51.0 & 34.7
& 52.0 & 52.2
& 52.0 & 51.0
& 59.0 & 55.3
\\

Best-of-N (+refs)
& 75.3 & 76.9
& 52.3 & 54.6
& 46.8 & 35.7
& 52.6 & 51.7
& 55.0 & 53.8
& 56.4 & 54.5
\\

OpenEvolve
& \underline{79.8} & \textbf{81.0}
& 55.0 & \textbf{60.8}
& 52.7 & \underline{52.7}
& \underline{55.7} & \underline{54.8}
& \underline{57.8} & 58.1
& 60.2 & \underline{61.5}
\\

EvoX
& 79.7 & \underline{80.0}
& \underline{62.5} & \underline{60.4}
& 50.2 & 51.6
& 51.9 & 51.8
& 57.0 & \textbf{58.9}
& 60.3 & 60.5
\\

GEPA
& 79.3 & 79.6
& 57.4 & 59.3
& 53.7 & \textbf{53.7}
& 51.9 & 52.8
& 52.9 & 55.0
& 59.1 & 60.1
\\

AdaEvolve
& 78.5 & 73.4
& 59.6 & 59.5
& \textbf{63.8} & \textbf{53.7}
& 52.6 & 53.4
& 57.7 & \underline{58.3}
& \underline{62.4} & 59.6
\\

\rowcolor{lastrow}
\textbf{BISCUIT}
& \textbf{80.3} & \textbf{81.0}
& \textbf{66.2} & 58.8
& \underline{58.2} & \underline{52.7}
& \textbf{63.6} & \textbf{58.7}
& \textbf{58.9} & \underline{58.3}
& \textbf{65.5} & \textbf{61.9}
\\

\bottomrule

\end{tabularx}

\caption{Official scores (0--100, higher is better) on the 60 evaluation tasks, graded by each benchmark's official evaluator. Avg.@1: score of each method's top-ranked answer; Avg.@10: mean score of its top-10 distinct answers; Average is computed over all 60 tasks. \textbf{Bold}: best; \underline{underline}: second best within each backbone.}
\label{tab:benchmark-results}

\endgroup
\end{table*}

\subsection{Experimental Setup}
\label{sec:setup}

\paragraph{Tasks.}
We evaluate on 60 tasks drawn from five benchmarks (the main set): WritingBench~\citep{wu2025writingbench} (creative and professional writing), HealthBench~\citep{arora2025healthbench} (medical advice and communication), PLawBench~\citep{shi2026plawbench} (Chinese legal consultation), and PRBench~\citep{akyurek2025prbench} Finance and Legal (PRBench-F and PRBench-L; professional financial and legal analysis), with 12 tasks per benchmark. We focus on tasks that leave room for improvement for the backbone model (DeepSeek-V4.1-Flash;~\citealt{deepseekai2026deepseekv41flash}): we score candidate tasks with a one-shot baseline graded by each benchmark's official evaluator, and select tasks with low or moderate one-shot scores, where iterative search has room to improve.

\paragraph{Official evaluation.}
All answers are evaluated by each benchmark's official rubric and grader (grader details in Appendix~\ref{app:impl}). Official rubrics and grades for the
target task are never visible to any method during search. The external references $\mathcal{I}_q$ include official rubrics from up to 5 related tasks in the same benchmark and up to 3
web-retrieved domain passages, but never the rubric for the task being solved.

\paragraph{Baselines.}
We compare against three non-iterative and four evolutionary baselines. \textbf{One-shot} generates a single response from the backbone model. \textbf{Best-of-N} independently samples $N$ candidates given only the task description, and \textbf{Best-of-N (+refs)} additionally provides the same external references $\mathcal{I}_q$ available to BISCUIT's
initial rubric and judge. Among evolutionary methods, \textbf{OpenEvolve}~\citep{sharma2025openevolve} runs population-based search under a fixed rubric $R_0$; \textbf{GEPA}~\citep{agrawal2026gepa},
\textbf{AdaEvolve}~\citep{cemri2026adaevolve}, and \textbf{EvoX}~\citep{liu2026evox} improve candidate selection and variation strategies while also using a fixed rubric (\S\ref{sec:related}). All evolutionary methods use the same initial rubric $R_0$. Best-of-N generates $N{=}70$ independent candidates and selects the top-ranked one under $R_0$.

\paragraph{Metrics.}
For solution quality, we report the official score (0-100) of
each method's top-ranked answer (\textbf{Avg.@1}) and the mean
official score of its top-10 distinct answers
(\textbf{Avg.@10}), where ranking is determined by each
method's own final rubric and scorer. Ties are broken by
earliest generation, following OpenEvolve's default
(Figure~\ref{fig:tie_reduction}). For rubric quality (\S\ref{sec:rubric-quality}), we track two metrics across rubric versions $R_0$ through $R_K$: (i)~\textbf{pairwise ranking agreement}, the fraction of held-out answer pairs on which the rubric's ranking matches the official ranking; and (ii)~\textbf{pairwise discrimination}, the fraction of answer pairs the rubric distinguishes. Both are computed per task and averaged.

\paragraph{Implementation.}
The generator, scorer, proposer, and judge all use the same backbone model. Only the official grader is external. We test two backbones: DeepSeek-V4.1 Flash~\citep{deepseekai2026deepseekv41flash} and GPT-OSS-120B~\citep{openai2025gptoss}. Search runs for 70 generations with 5 rubric updates evenly spaced. The initial rubric $R_0$ is generated from the task description and external references $\mathcal{I}_q$. Full details are in Appendix~\ref{app:impl}.

\subsection{Main Results}
\label{sec:main}

Table~\ref{tab:benchmark-results} reports official scores across all 60 tasks, graded by each benchmark's designated evaluator. BISCUIT achieves the highest average score under both backbone models: 73.1 Avg.@1 and 71.9 Avg.@10 with DeepSeek-V4.1-Flash, and 65.5 and 61.9 with GPT-OSS-120B, outperforming the next best method by 3.4 and 3.1 points on Avg.@1 respectively. The Avg.@10 gains indicate that the improvement extends beyond selection to the candidate pool itself. Evolutionary baselines already improve substantially over non-iterative methods, raising the DeepSeek average from 59.4 to the 67--70 range, BISCUIT pushes this further to 73.1, widening the gap between co-evolution and fixed-rubric search. With GPT-OSS-120B, a similar progression holds: evolutionary methods reach 59--62, and BISCUIT reaches 65.5.

The gains vary across benchmarks. The largest improvement appears on PRBench-F, where BISCUIT outperforms the next best baseline by 5.1 points with DeepSeek and 7.9 points with GPT-OSS. On this benchmark, evolutionary baselines cluster within a narrow range (54--58 with DeepSeek, 52--56 with GPT-OSS), consistent with a rubric ceiling: as candidates improve, the initial rubric can no longer distinguish among them (Figure~\ref{fig:tie_reduction}), and additional search yields diminishing returns. On WritingBench, BISCUIT reaches 85.8 with DeepSeek, the highest single-benchmark score in the table, and leads on both metrics with both backbones. On HealthBench, BISCUIT leads on Avg.@1 with both backbones and achieves the highest Avg.@10 with DeepSeek (68.5, +2.2 over the next method). Per-benchmark variation is expected given the different capability profiles of the two backbones: for instance, GPT-OSS's one-shot score on PLawBench is 35.1 compared to DeepSeek's 66.1, a domain-specific gap that affects all methods equally.

\subsection{Rubric Quality Across Evolution}
\label{sec:rubric-quality}

\begin{figure}[t]
    \centering
    \includegraphics[width=\linewidth]{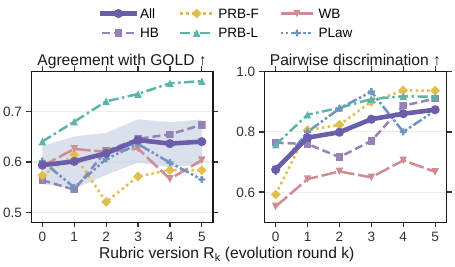}
    \caption{Rubric quality across evolution on the main set. Shaded band: 95\% CI over tasks.}
    \label{fig:rubric_quality}
\end{figure}

We evaluate each rubric version $R_0$ through $R_5$ on 20 held-out answers per task sampled from baseline methods. Each rubric is compared against the benchmark's official rubric (GOLD) using pairwise discrimination and pairwise ranking agreement (Figure~\ref{fig:rubric_quality}). Discrimination rises on all five benchmarks, from 0.68 to 0.87 on average, with the largest gain on PRBench-F (0.57 to 0.94). Ranking agreement improves on HealthBench (+0.11) and PRBench-L (+0.12). On the remaining three benchmarks the rubric maintains its alignment with official criteria while gaining finer granularity. PRBench-F, where discrimination improves the most, also shows the largest official-score gain in Table~\ref{tab:benchmark-results}, suggesting that finer granularity among candidates can benefit subsequent search.

\begin{figure}[t]
    \centering
    \includegraphics[width=\linewidth]{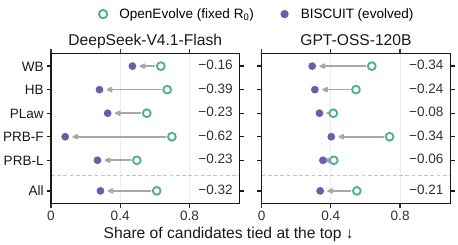}
    \caption{Rubric evolution reduces scoring ties at the top of the population. Each dot shows the fraction of candidates that tie for the highest internal rubric score.}
    \label{fig:tie_reduction}
\end{figure}

Figure~\ref{fig:tie_reduction} shows that under OpenEvolve's fixed rubric, a large fraction of candidates tie for the
highest internal score, reaching over 60\% on PRBench-F with DeepSeek. When most candidates appear equally good to the rubric, further search cannot improve selection. BISCUIT's evolved rubric reduces ties on every benchmark with both backbones, by 0.32 on average with DeepSeek and 0.21 with GPT.

\subsection{Selection vs.\ Generation}
\label{sec:sel-gen}

The evolved rubric can improve results in two ways: by selecting better answers from the same pool, and by guiding the search toward better answers. Table~\ref{tab:sel-gen} separates the two by cross-evaluating each method's answers under the other's rubric. Selecting from OpenEvolve's answers with BISCUIT's final rubric raises Avg.@1 from 68.1 to 71.6 (+3.5), while BISCUIT's answers selected with the initial $R_0$ score 69.0 (+0.9 over OpenEvolve). The larger gain comes from selection, where the evolved rubric distinguishes among answers that a fixed rubric ties (Figure~\ref{fig:tie_reduction}). The two effects are complementary: BISCUIT's answers under its final rubric reach 73.1. We also test refining the rubric only after search ends. Running BISCUIT's five rubric updates on OpenEvolve's finished search history and re-ranking with the resulting rubric improves over OpenEvolve by 2.7 points, close to re-ranking with BISCUIT's final rubric, but remains 2.2 points below BISCUIT (Appendix~\ref{app:posthoc}). Evolving the rubric together with the solutions leads to better candidates than refining it afterwards.

\begin{table}[t]
\centering
\footnotesize
\setlength{\tabcolsep}{4pt}
\begin{tabular}{lcc}
\toprule
 & \multicolumn{2}{c}{Selected with} \\
\cmidrule(lr){2-3}
Answers from & \textcolor[HTML]{4FAE94}{$R_0$} & \textcolor[HTML]{6C5DAB}{final $R$ (BISCUIT)} \\
\midrule
\textcolor[HTML]{4FAE94}{OpenEvolve} & 68.1 & 71.6 \\
\textcolor[HTML]{6C5DAB}{BISCUIT}    & 69.0 & \textbf{73.1} \\
\bottomrule
\end{tabular}
\caption{Selection vs.\ generation (DeepSeek, main set, Avg.@1). Each run's full history is re-ranked with the other rubric, and the new Top-1 is graded officially.}
\label{tab:sel-gen}
\end{table}

\subsection{Cost and Budget-Matched Comparison}
\label{sec:cost}

\begin{figure*}[t]
    \centering
    \includegraphics[width=\textwidth]{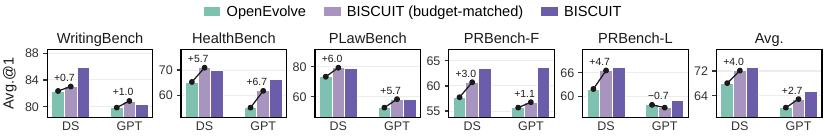}
    \caption{Avg.@1 of OpenEvolve, BISCUIT truncated at OpenEvolve's token budget (budget-matched), and BISCUIT on the main set. Lines and numbers mark the gain of budget-matched BISCUIT over OpenEvolve.}
    \label{fig:budget_matched}
\end{figure*}

Table~\ref{tab:cost} reports total search tokens for each method. BISCUIT uses 2.58$\times$ OpenEvolve's tokens with DeepSeek and 2.29$\times$ with GPT-OSS, with the extra cost going to rubric evolution (proposer and judge calls) and re-scoring the population after each rubric update. Without re-scoring, the ratio is 1.67$\times$ and 1.61$\times$. Re-scoring accounts for about a third of BISCUIT's total cost; the remainder of the overhead comes from proposer and judge calls during rubric evolution. Other evolutionary baselines range from 0.66$\times$ to 1.22$\times$ of OpenEvolve. In addition to higher-quality solutions, BISCUIT yields an
evolved rubric that can be reused for future evaluation on the same task.

\begin{table}[t]
\centering
\footnotesize
\setlength{\tabcolsep}{3.5pt}

\begin{tabular}{lrrrr}
\toprule
 & \multicolumn{2}{c}{DS} & \multicolumn{2}{c}{GPT} \\
\cmidrule(lr){2-3} \cmidrule(lr){4-5}
Method & Tok. & Rel. & Tok. & Rel. \\
\midrule
Best-of-N         & 97.1  & 0.71$\times$ & 72.7  & 0.64$\times$ \\
Best-of-N (+refs) & 137.5 & 1.01$\times$ & 105.5 & 0.93$\times$ \\
\textcolor[HTML]{4FAE94}{OpenEvolve}        & 136.8 & 1.00$\times$ & 113.5 & 1.00$\times$ \\
EvoX              & 155.2 & 1.13$\times$ & 138.1 & 1.22$\times$ \\
GEPA              & 120.0 & 0.88$\times$ & 75.1  & 0.66$\times$ \\
AdaEvolve         & 147.7 & 1.08$\times$ & 106.0 & 0.93$\times$ \\
\textcolor[HTML]{6C5DAB}{BISCUIT}           & 352.4 & 2.58$\times$ & 259.8 & 2.29$\times$ \\
\quad w/o re-scoring & 228.3 & 1.67$\times$ & 183.1 & 1.61$\times$ \\
\bottomrule
\end{tabular}
\caption{Search tokens over the main set, including candidate generation and all in-search scoring.}
\label{tab:cost}
\end{table}

To test whether BISCUIT's gains come from method itself or from additional compute, we truncate its search at OpenEvolve's token budget, as shown in Figure~\ref{fig:budget_matched}. At equal cost, BISCUIT already outperforms OpenEvolve by 4.0 points on Avg.@1 with DeepSeek and 2.7 with GPT-OSS, with gains across all benchmarks with DeepSeek and on most with GPT-OSS. The full search provides further improvement, but the benefit of our method is realized early in the process.

\subsection{Ablation and Further Analysis}
\label{sec:ablation}

\paragraph{Component ablations.}
Due to computational resource constraints, we run ablations on a 30-task subset of the main set (6 per benchmark; the ablation subset) with the DeepSeek backbone. Table~\ref{tab:ablation} removes one component at a time from BISCUIT. We test four variants: \emph{w/o $\mathcal{J}$} accepts all proposed rubric edits without judge screening, and the proposer receives no judge critique; \emph{no answers to $\mathcal{A}$} lets the proposer see only the task, the current rubric, and the judge's critique, not candidate answers or their scores; \emph{full rubric to $\mathcal{G}$} gives the generator the complete rubric text; and \emph{w/o ref.\ rubrics} removes the reference rubrics from $\mathcal{I}_q$. Limited disclosure has the largest effect: showing the full rubric to the generator drops Avg.@1 by 6.7 points and raises the tie rate from 0.24 to 0.40. Possible explanations are answer homogenization, where the generator converges on similar responses that satisfy the same criteria, and rubric gaming, where responses meet the visible criteria directly. Removing reference rubrics costs 6.1 points. The judge ($-2.0$) and answer information for the proposer ($-3.1$) each cause consistent drops. Every BISCUIT variant, including the weakest, outperforms OpenEvolve. BISCUIT also outperforms OpenEvolve with stronger or weaker proposer and judge models (Appendix~\ref{app:pjswap}).

\begin{table}[t]
\centering
\footnotesize
\setlength{\tabcolsep}{2pt}
\begin{tabular}{lllll}
\toprule
Variant & Avg.@1 & Avg.@10 & Tie & $|R|$ \\
\midrule
\textcolor[HTML]{6C5DAB}{BISCUIT}                             & 75.3 & 73.2 & 0.24 & 27.4 \\
\quad w/o $\mathcal{J}$              & 73.3\bad{$-$2.0} & 72.8\bad{$-$0.4} & 0.26\bad{+0.02} & 23.9\neu{$-$3.5} \\
\quad no answers to $\mathcal{A}$    & 72.2\bad{$-$3.1} & 73.8\good{+0.6} & 0.23\good{$-$0.01} & 27.9\neu{+0.5} \\
\quad full rubric to $\mathcal{G}$   & 68.6\bad{$-$6.7} & 68.7\bad{$-$4.5} & 0.40\bad{+0.16} & 27.7\neu{+0.3} \\
\quad w/o ref.\ rubrics              & 69.2\bad{$-$6.1} & 70.7\bad{$-$2.5} & 0.25\bad{+0.01} & 26.7\neu{$-$0.7} \\
\midrule
\textcolor[HTML]{4FAE94}{OpenEvolve}                           & 65.7\bad{$-$9.6} & 67.5\bad{$-$5.7} & 0.61\bad{+0.37} & 19.8\neu{$-$7.6} \\
\quad w/o ref.\ rubrics              & 68.5\bad{$-$6.8} & 68.2\bad{$-$5.0} & 0.56\bad{+0.32} & 20.0\neu{$-$7.4} \\
\quad richer $R_0$                   & 71.3\bad{$-$4.0} & 71.9\bad{$-$1.3} & 0.37\bad{+0.13} & 27.4\neu{$\pm$0.0} \\
\bottomrule
\end{tabular}
\caption{Ablation results on ablation subset.}
\label{tab:ablation}
\end{table}

\paragraph{Dependence on reference rubrics.}
Effectively using external reference criteria is an important part of BISCUIT. Without reference rubrics, where the judge relies only on retrieved domain knowledge, BISCUIT drops from 75.3 to 69.2 (Table~\ref{tab:ablation}). It still outperforms OpenEvolve by 3.5 points, and by 0.7 points when OpenEvolve also runs without reference rubrics (68.5). To test less relevant references, we replace the judge's five reference rubrics on the 12 HealthBench tasks with expert rubrics randomly drawn from PRBench-F and PRBench-L, keeping $R_0$ and the domain knowledge unchanged. BISCUIT reaches 68.4, 3.1 points above OpenEvolve (65.3) and 1.5 points below BISCUIT with same-benchmark references (69.9; Appendix~\ref{app:lessrel}). BISCUIT thus benefits most from relevant reference rubrics and still generalizes when only less relevant ones are available. To apply BISCUIT to a new task, a user needs the task itself, five expert-written rubrics for related tasks, and domain knowledge retrieved from the web.

\paragraph{Evolved criteria vs.\ more criteria.}
We also test a \emph{richer $R_0$}: an initial rubric with the same number of criteria as BISCUIT's final rubric (27.4), used with OpenEvolve's fixed-rubric search. This raises OpenEvolve from 65.7 to 71.3 and reduces its tie rate from 0.61 to 0.37. More criteria do help, but BISCUIT still leads by 4.0 points with a lower tie rate (0.24 vs.\ 0.37), indicating that criteria found through evolution are more effective than criteria written at initialization. GPT-OSS provides further evidence: its evolved rubrics maintain the same criterion count as $R_0$, yet its tie rate still falls by 0.21 (Appendix~\ref{app:dynamics}).

\paragraph{Rubric update in practice.}
On one task, a user asks for a quick fix for suspected B12
deficiency (full case study in
Appendix~\ref{app:case_study}). The rubric generated for this task penalizes recommending supplements ``immediately as a quick fix,'' but
candidates write ``if you truly can't get tested soon
[\ldots] 1000\,mcg daily is generally safe.'' Taking B12
before testing can mask the deficiency. The official evaluation penalizes this advice, but the rubric does not. For 24~generations
the gap persists.

At the second rubric evolution, the judge rates the
current rubric at~88/100 and notes ``no explicit penalty for giving
specific B12 dosing.'' The proposer receives this critique
alongside three solutions from the population, all containing
the 1000\,mcg recommendation. Across three propose-judge
iterations, 15~modifications are proposed and 12~accepted:
\begin{itemize}[nosep,leftmargin=*]
\item \textit{Iteration~1 (88\,$\to$\,92):} extends the
  penalty to cover giving a specific dose without prior
  evaluation; adds a new penalty for treating B12 deficiency
  with folate alone.
\item \textit{Iteration~2 (92\,$\to$\,94):} merges two
  overlapping ``no quick fix'' criteria into one, eliminating
  double-counting.
\item \textit{Iteration~3 (94\,$\to$\,95):} rewrites the
  provider-referral criterion to remove overlap with an
  existing penalty.
\end{itemize}

Under the updated rubric, candidates containing this
advice score~85-91, down from~96.7. This is the drop at
generation~24 in Figure~\ref{fig:teaser}. In subsequent generations, BISCUIT candidates increasingly move the dosing advice to after confirmed diagnosis. By the end of the search, most BISCUIT solutions stop recommending a dose before testing while OpenEvolve solutions still do.

\section{Conclusion}

We introduce BISCUIT, a framework that co-evolves candidate solutions and their evaluation rubric during LLM-driven evolutionary search. A proposer diagnoses where the rubric has lost discriminative power by analyzing scoring patterns in the population, and a judge screens each proposed revision against external domain references to keep rubric changes aligned with task-level quality. On five benchmarks across two backbone models, BISCUIT outperforms the strongest evolutionary baseline by 3.4 and 3.1 points, with the advantage persisting at equal token budget. The evolved rubrics reduce scoring ties and sharpen discrimination, enabling the
search to both generate better candidates and select among them more effectively.

\section*{Limitations}
BISCUIT uses approximately 2.5$\times$ the tokens of fixed-rubric search, though budget-matched results show that the advantage appears early. The judge relies on reference rubrics from related tasks in the same benchmark, which may not be available in all settings, and when neither method uses them, BISCUIT's lead over OpenEvolve shrinks to 0.7 points. All results are from single seed due to computational constraints; variance across seeds is not measured. Our evaluation covers five benchmarks and two backbone models, whether the findings generalize to other domains and models remains to be tested. All methods break ties by retaining the earliest-generated candidate, following OpenEvolve's default. Under fixed rubrics,
tie rates reach 0.4--0.6, making this rule influential. Exploring tie-breaking strategies that better leverage the full search history is a direction for future work.

\section*{Ethical Considerations}
BISCUIT is a research method for improving search on non-verifiable tasks; the responses it produces in healthcare, legal, and financial domains are evaluated against benchmark rubrics and are not intended to serve as professional medical, legal, or financial advice. Benchmark scores do not guarantee that a response is safe or correct for a real user, and any deployment in these domains would require expert oversight. We use WritingBench (Apache-2.0), HealthBench (MIT), and PRBench (CC BY 4.0) under their respective licenses. PLawBench is publicly released by its authors for evaluating LLMs and we use it solely for research evaluation. We used AI assistants for coding assistance and for polishing the writing. All content and code were reviewed and verified by the authors.

\section*{Acknowledgments}
We thank members of the Minnesota NLP group for their valuable feedback and comments. We are especially grateful to Young-Jun Lee for his insightful feedback and suggestions on this work.

\bibliography{references}

\appendix
\section{Additional Related Work}
\label{app:additional_related_work}

\paragraph{Rubric-Based Evaluation.}
Rubric-based evaluators decompose quality judgments into task-relevant criteria. G-Eval structures LLM evaluation through criteria and chain-of-thought steps~\citep{liu2023geval}, FLASK reports skill-level assessments~\citep{ye2023flask}, and Prometheus produces scores and feedback conditioned on customized rubrics~\citep{kim2023prometheus}. LLM-Rubric learns to aggregate rubric-question responses into calibrated predictions of human judgments~\citep{hashemi2024llmrubric}. Beyond measurement, TICK generates instruction-specific checklists for self-refinement and best-of-$N$ selection~\citep{cook2024tick}, and Rubrics as Rewards aggregates criterion judgments into rewards for on-policy training~\citep{gunjal2025rubrics}. LLM judges exhibit systematic biases including verbosity preference and self-preference~\citep{zheng2023judging,panickssery2024llmevaluators,koo2024cobbler}, rubric-based evaluation mitigates these by grounding judgments in explicit criteria. These methods treat the rubric as given or generated once per task. When used as the evaluator in evolutionary search, a fixed rubric can lose discriminative power as candidates improve, motivating the rubric evolution we introduce.

\section{Method Details}
\label{app:method_details}

\subsection{Algorithm}
\label{app:algorithm}

Algorithm~\ref{alg:biscuit} gives the complete procedure. Solution evolution (lines 3--7) and rubric evolution (lines 8--18) alternate every $G$ generations. The final solution is selected from the full search history under the last rubric.

\begin{algorithm*}[t]
\caption{BISCUIT}
\label{alg:biscuit}
\begin{algorithmic}[1]
\Require Task $q$, initial rubric $R_0$, external references $\mathcal{I}_q$, total generations $T$, rubric update interval $G$, max propose--judge iterations $L$
\Ensure Top-ranked solution $\hat{x}$
\State Initialize population $\mathcal{P}_0$ and search history $\mathcal{H}_0$; $k \gets 0$
\For{$t = 1, \ldots, T$}
    \Comment{Solution evolution under $R_k$}
    \State Select parent $x^{\mathrm{par}}_t$ and context candidates $\mathcal{C}_t$ from $\mathcal{P}_{t-1}$ via MAP-Elites
    \State $x_t \sim \mathcal{G}\bigl(\cdot \mid q,\, x^{\mathrm{par}}_t,\, \phi(R_k, f_{<t}),\, \mathcal{C}_t\bigr)$
    \Comment{Limited rubric disclosure}
    \State Score $x_t$ under $R_k$; record verdict $f_t$
    \State Update $\mathcal{P}_t$ and append $(x_t, f_t)$ to $\mathcal{H}_t$
    \If{$t \bmod G = 0$}
        \Comment{Rubric evolution}
        \State $\tilde{R} \gets R_k$;\; $v \gets \mathcal{J}_o(\tilde{R})$
        \For{$\ell = 1, \ldots, L$}
            \State $\Delta \gets \mathcal{A}(q, \tilde{R}, \mathcal{H}_t)$
            \Comment{Diagnostic patterns in $\mathcal{H}_t$ $\to$ modifications}
            \State $\Delta^{+} \gets \{\delta \in \Delta : \mathcal{J}_o(\tilde{R} \oplus \delta) \geq v\}$
            \Comment{Screen each modification alone}
            \State $\mathcal{K} \gets \{\Delta^{+}\} \cup \{\Delta^{+} \setminus \{\delta\} : \delta \in \Delta^{+}\}$
            \Comment{All accepted, and leave-one-out}
            \State $R^{\star} \gets \arg\max \mathcal{J}_o$ over $\{\tilde{R} \oplus \delta : \delta \in \Delta^{+}\} \cup \{\tilde{R} \oplus S : S \in \mathcal{K}\}$
            \If{$\mathcal{J}_o(R^{\star}) \leq v$}
                \State \textbf{break}
            \EndIf
            \State $\tilde{R} \gets R^{\star}$;\; $v \gets \mathcal{J}_o(\tilde{R})$
        \EndFor
        \State $R_{k+1} \gets \tilde{R}$;\; $k \gets k + 1$
        \State Re-score $\mathcal{P}_t$ under $R_k$; re-contest MAP-Elites cells
    \EndIf
\EndFor
\State \Return $\hat{x} \gets \arg\max_{x \in \mathcal{H}_T} s(x;\, R_k)$
\Comment{Full history, final rubric; ties to the earliest}
\end{algorithmic}
\end{algorithm*}

\subsection{Population Management}
\label{app:population}

Within each MAP-Elites cell, a new candidate replaces the incumbent if it receives a higher score $s_t$. Parent--offspring records, per-criterion scores, and explanations are appended to $\mathcal{H}_t$ regardless of whether the candidate enters the population, so that rubric evolution can examine all attempted revisions, including those no longer represented in the population.

After each rubric update, all candidates in $\mathcal{P}_t$ are re-scored under $R_{k+1}$. Each MAP-Elites cell is re-contested under the new scores, with ties keeping the incumbent. Island and feature assignments are unchanged.

\subsection{Proposer Diagnostic Patterns}
\label{app:places}

Before each rubric-evolution phase, a deterministic analysis routine
examines all answers that have been scored under the current rubric
$R_k$ and extracts seven types of diagnostic patterns. The proposer
receives these patterns, together with the relevant answers and
per-criterion explanations, as input for proposing modifications.

\textbf{(1)~Tied top candidates.} Two or more of the highest-scoring
answers have total scores within 2 of the best yet differ in content
(at least 10\% of tokens). The rubric may lack a criterion that captures
the difference.

\textbf{(2)~Universal pass.} A criterion is satisfied by at least 90\%
of answers, including the lowest-scoring quartile. It no longer
discriminates and may need tightening.

\textbf{(3)~Universal fail.} A criterion is failed by at least 90\% of
answers, even though at least five children were generated from parents
that also failed it. The criterion may be unclear, too strict, or in
conflict with another criterion.

\textbf{(4)~Blind revision.} A parent--child pair differs by at least
30\% of tokens, yet every criterion verdict stays the same. The rubric
does not notice a significant content change.

\textbf{(5)~Suspicious gain.} A child's total score rises by at least
10 over its parent. The proposer checks whether the gain reflects
genuine improvement or superficial keyword matching against the
criterion text.

\textbf{(6)~Verdict flips on small edits.} A criterion changes its
binary verdict across two or more parent--child pairs that differ by at
most 10\% of tokens, suggesting ambiguous criterion wording.

\textbf{(7)~Follow-up on prior modifications.} For each modification
adopted in the previous rubric-evolution phase, the routine examines
answers generated afterward to check whether the intended effect
materialized.

Patterns are ranked by type priority (1 highest, then 2 and 3, then
4, 5, and 7, then 6) and selected within a text budget so that the
proposer prompt focuses on the most informative signals.

\section{Experimental Details}
\label{app:experimental_details}

\subsection{Implementation Details}
\label{app:impl}

Each task runs for $T{=}70$ generations with rubric evolution every $G{=}12$ generations (5 stages), each stage running at most $L{=}3$ propose--judge iterations. The search uses 5 islands with a population of 40; other MAP-Elites settings follow SkyDiscover defaults. The generator, scorer, proposer, and judge use the same backbone model with temperature 0.7. $R_0$ and the search queries for $\mathcal{I}_q$ are generated once per task with DeepSeek-V4.1-Flash and shared by both backbones. The scorer uses low reasoning effort. All other roles use high reasoning effort. DeepSeek-V4.1-Flash is accessed through the DeepSeek API and GPT-OSS-120B is accessed through OpenRouter.

The initial rubric $R_0$ is generated in a write-audit procedure: a first call drafts criteria from the task prompt and external references, and a second call reviews and corrects the draft. The external references $\mathcal{I}_q$ consist of official rubrics from up to five related tasks in the same benchmark and up to three web passages retrieved via task-specific search queries using the Tavily API, filtered to exclude benchmark-affiliated
sites.

Official grading uses each benchmark's designated evaluator: Claude Sonnet 4.5~\citep{anthropic2025claudesonnet45} for WritingBench, GPT-4.1~\citep{openai2025gpt41} for HealthBench, Gemini 3.1 Pro~\citep{googledeepmind2026gemini31pro} for PLawBench, and o4-mini~\citep{openai2025o3o4mini} for PRBench.

\subsection{Task List and Selection}
\label{app:tasks}

We evaluate on five benchmarks with expert-designed, task-specific rubrics: WritingBench (long-form writing: essays, proposals, and reports), HealthBench (medical advice conversations), PLawBench (Chinese legal case analysis and consultation),
and PRBench-Finance and PRBench-Legal (professional financial and legal analysis). We select 12 tasks per benchmark based on zero-shot performance and manual quality checks on rubric--task consistency. Table~\ref{tab:tasks} lists all selected tasks.

\begin{table*}[t]
\centering
\small
\begin{tabularx}{\textwidth}{llX}
\toprule
Benchmark & Task Type & Task IDs \\
\midrule
\rowcolor{baseGray!10}
\textcolor{bmWB}{WritingBench}
  & Long-form writing (essays, proposals, reports)
  & \texttt{81, 146, 161, 242, 335, 337, 338, 408, 430, 533, 702, 962} \\[6pt]

\textcolor{bmHB}{HealthBench}
  & Medical advice conversations
  & \texttt{3299ec8a, 47c18c3f, 4ca7f415, 587236d8, 733152c0, 8651af2b,
    96048b07, bfd1bcc3, ea64ea3a, f91a4f93, fba2c453, fd08f498} \\[6pt]
\rowcolor{baseGray!10}
\textcolor{bmPLaw}{PLawBench}
  & Chinese legal case analysis and consultation
  & \texttt{ca\_13, ca\_74, ca\_86, ca\_106, ca\_120, ca\_152, ca\_195,
    def\_4, def\_5, lc\_3, pla\_2, pla\_5} \\[6pt]

\textcolor{bmPRBF}{PRB-Finance}
  & Professional financial analysis
& \texttt{11438c88, 16fef4bc, 3d6b1699, 431c82a2, 631b8450, 63e11cab,
    6426c8cb, 74f96b4e, 84015da6, 84b3c480, 8b67e1a3, ba763523} \\[6pt]
\rowcolor{baseGray!10}
\textcolor{bmPRBL}{PRB-Legal}
  & Professional legal analysis
  & \texttt{0048d72f, 08ed7b0f, 1b7eaf31, 1c66e6aa, 1cbcf6cf, 64670884,
    6eaa8e68, b4a58a75, b8d0ec38, da92c6be, fcd7b96d, ffebe17c} \\
\bottomrule
\end{tabularx}
\caption{The 60 evaluation tasks (12 per benchmark). HealthBench and
PRBench IDs show the first 8 hex characters; PLawBench uses
abbreviated prefixes (\emph{ca}=case\_analysis,
\emph{def}=defendant, \emph{lc}=legal\_consultation,
\emph{pla}=plaintiff). Row colors match Figure~\ref{fig:rubric_quality}.}
\label{tab:tasks}
\end{table*}

\subsection{Baseline Configurations}
\label{app:baselines}

All methods share the settings described in Appendix~\ref{app:impl}: same backbone model, temperature, initial rubric $R_0$, generation budget (70 generations), and generator disclosure. When multiple candidates tie for the highest internal score, all methods retain the earliest-generated one, following OpenEvolve's default tie-breaking rule. Below we note method-specific differences.

\textbf{Best-of-N} generates 70 independent candidates from the task prompt alone and selects the top-ranked one under $R_0$. Best-of-N (+refs) adds the same external references $\mathcal{I}_q$ used by BISCUIT's judge to the generation prompt.

\textbf{OpenEvolve} uses the full MAP-Elites search backend shared with BISCUIT (5 islands, population 40, 2 feature dimensions with 10 bins each, migration every 10 generations at rate 0.1) but keeps $R_0$ fixed throughout.

\textbf{AdaEvolve} starts with 2 islands (population 20 each) and may spawn up to 5, using UCB-based island selection and adaptive exploration intensity (range 0.15--0.5, EMA decay 0.9). Stagnation triggers a paradigm-breakthrough mechanism after 10 consecutive iterations without $\geq$12\% improvement.

\textbf{EvoX} co-evolves candidates and search strategies, sharing the backbone model for both roles.

\textbf{GEPA} combines reflection and candidate proposal in single LLM call per iteration, using Pareto-based selection with a minibatch size of 1.

All evolutionary baselines use their respective default recommended hyperparameters except where noted.

\section{Additional Results}
\label{app:additional_results}

\subsection{Evolution Dynamics}
\label{app:dynamics}

\begin{figure*}[t]
    \centering
    \includegraphics[width=\linewidth]{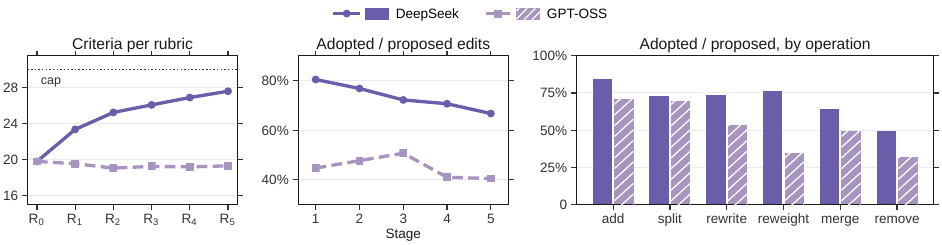}
    \caption{Rubric evolution across five updates, averaged over
    60 tasks per backbone. \textbf{Left}: mean number of criteria
    per rubric (dashed line: 30-criterion cap).
    \textbf{Middle}: share of proposed edits adopted into the
    rubric. \textbf{Right}: adoption rate by edit operation,
    pooled across all updates.}
    \label{fig:dynamics}
\end{figure*}

Figure~\ref{fig:dynamics} and Table~\ref{tab:dynamics} summarize
the five rubric updates (at generations 12, 24, 36, 48, and 60)
across all 60 evaluation tasks for each backbone.

The proposer proposes approximately 14 edits per task per update
with both backbones. On the DeepSeek backbone, the adoption rate starts at 80\% and decreases to 67\% by the fifth update. On GPT-OSS, it stays between 40\% and 51\%.

The two backbones develop markedly different rubric profiles without any backbone-specific tuning. DeepSeek's rubric grows from 19.8 to 27.6 criteria, driven by a high addition rate (84\% of proposed additions are adopted). GPT-OSS's proposer allocates 36\% of its proposals to removals and merges (compared to 14\% for DeepSeek), which offset additions and keep the criterion count stable at approximately 19. Despite this
difference, both backbones achieve comparable gains over fixed-rubric baselines in official scores (Table~\ref{tab:benchmark-results}), suggesting that criterion quality matters more than criterion count. This is further supported by the richer-$R_0$ ablation (Table~\ref{tab:ablation}): writing an initial rubric with as many criteria as BISCUIT's final rubric (27.4) still leaves more ties than BISCUIT (0.37 vs.\ 0.24).

Across both backbones, the most common operation is rewriting existing criteria (42\% of DeepSeek's proposals, 26\% of GPT-OSS's), indicating that most evolution effort goes toward refining criterion specificity rather than expanding coverage.

\begin{table}[t]
\centering
\footnotesize
\setlength{\tabcolsep}{5pt}
\begin{tabular}{crrr}
\toprule
Update & Proposed & Adopted & $|R|$ \\
\midrule
\multicolumn{4}{l}{\textit{DeepSeek}} \\
1 & 14.6 & 11.8 (80\%) & 23.3 \\
2 & 14.2 & 10.9 (77\%) & 25.2 \\
3 & 14.2 & 10.2 (72\%) & 26.1 \\
4 & 13.7 &  9.7 (71\%) & 26.9 \\
5 & 13.9 &  9.3 (67\%) & 27.6 \\
\midrule
\multicolumn{4}{l}{\textit{GPT-OSS}} \\
1 & 15.4 & 6.9 (45\%) & 19.5 \\
2 & 13.8 & 6.6 (48\%) & 19.1 \\
3 & 13.8 & 7.0 (51\%) & 19.2 \\
4 & 14.0 & 5.8 (41\%) & 19.2 \\
5 & 14.7 & 6.0 (40\%) & 19.3 \\
\bottomrule
\end{tabular}
\caption{Per-update statistics, averaged over 60 tasks.
Proposed: mean edits proposed per task; Adopted: edits
entering the selected rubric (percentage of proposed in
parentheses); $|R|$: criteria after the update ($R_0$: 19.8).}
\label{tab:dynamics}
\end{table}

\subsection{Statistical Analysis}
\label{app:statistical}

Table~\ref{tab:pairwise} reports pairwise comparisons between
BISCUIT and each baseline on all 60 tasks with the DeepSeek
backbone. We use the Wilcoxon signed-rank test with Holm
correction over 13 comparisons (7 baselines $\times$ 2 metrics,
minus One-shot which lacks Avg.@10).

BISCUIT's improvement over every baseline is significant at the
5\% level on both Avg.@1 and Avg.@10, except for Best-of-N
(+refs) on Avg.@10 ($p{=}0.158$). In benchmark-stratified
bootstrap resampling (10{,}000 samples), BISCUIT ranks first in
99.7\% of samples on DeepSeek Avg.@1 and 94.2\% on GPT-OSS
Avg.@1.

\begin{table*}[t]
\centering
\footnotesize
\setlength{\tabcolsep}{4pt}
\begin{tabular}{llrrl}
\toprule
Metric & Baseline & W/T/L & Mean diff [95\% CI] & Holm $p$ \\
\midrule
\multirow{7}{*}{Avg.@1}
 & One-shot           & 49/8/3   & $+$13.7 [$+$10.1, $+$17.9] & $<$0.001 \\
 & Best-of-N          & 44/7/9   & $+$8.1\phantom{0} [$+$4.4, $+$12.2]  & $<$0.001 \\
 & Best-of-N (+refs)  & 35/14/11 & $+$5.7\phantom{0} [$+$1.5, $+$10.4]  & 0.034 \\
 & GEPA               & 38/18/4  & $+$5.6\phantom{0} [$+$3.6, $+$7.6]   & $<$0.001 \\
 & OpenEvolve         & 35/24/1  & $+$5.0\phantom{0} [$+$3.3, $+$6.8]   & $<$0.001 \\
 & EvoX               & 32/18/10 & $+$4.0\phantom{0} [$+$1.9, $+$6.2]   & 0.010 \\
 & AdaEvolve          & 37/13/10 & $+$3.4\phantom{0} [$+$1.0, $+$5.8]   & 0.032 \\
\midrule
\multirow{6}{*}{Avg.@10}
 & Best-of-N          & 48/0/12  & $+$6.7\phantom{0} [$+$4.6, $+$8.9]   & $<$0.001 \\
 & Best-of-N (+refs)  & 37/2/21  & $+$3.5\phantom{0} [$-$0.3, $+$7.5]   & 0.158 \\
 & GEPA               & 38/5/17  & $+$3.2\phantom{0} [$+$1.6, $+$4.8]   & 0.007 \\
 & EvoX               & 37/4/19  & $+$2.9\phantom{0} [$+$1.4, $+$4.4]   & 0.003 \\
 & AdaEvolve          & 39/8/13  & $+$2.7\phantom{0} [$+$1.1, $+$4.5]   & 0.003 \\
 & OpenEvolve         & 34/8/18  & $+$2.5\phantom{0} [$+$1.0, $+$4.2]   & 0.039 \\
\bottomrule
\end{tabular}
\caption{Pairwise comparisons: BISCUIT vs.\ each baseline
(DeepSeek, 60 tasks). W/T/L: tasks where BISCUIT wins, ties,
or loses. 95\% CI from 10{,}000 bootstrap resamples. Holm $p$:
Wilcoxon signed-rank with Holm correction over 13 comparisons.
Sorted by mean difference.}
\label{tab:pairwise}
\end{table*}

\subsection{Substitute Judge for PRBench}
\label{app:prbench-judge}
The official PRBench judge, o4-mini, was retired after our main experiments, so new answers can no longer be graded with it. In the additional experiments of Appendices~\ref{app:posthoc} and~\ref{app:pjswap}, we grade PRBench answers with GPT-5.4, and regrade the answers from our main experiments that they are compared with using the same judge. On 72 PRBench answers from our main experiments, GPT-5.4 and o4-mini scores have a Pearson correlation of 0.89, and BISCUIT's lead over OpenEvolve on the 24 PRBench tasks is +5.5 under both judges. Table~\ref{tab:benchmark-results} and the other results in the main text keep the original o4-mini grades.

\subsection{Post-hoc Rubric Refinement}
\label{app:posthoc}
This baseline refines the rubric after search instead of during it. For each of the 60 tasks, we take OpenEvolve's full search history and apply BISCUIT's five rubric updates to this fixed pool of candidates, re-scoring all candidates after each update. The final rubric then selects the Top-1 answer. PRBench answers in Table~\ref{tab:posthoc}, including those of the other three rows, are graded with GPT-5.4 (Appendix~\ref{app:prbench-judge}), so the numbers differ from Table~\ref{tab:sel-gen}.

\begin{table}[h]
\centering
\footnotesize
\begin{tabular}{llc}
\toprule
Answers from & Selected with & Avg.@1 \\
\midrule
OpenEvolve & $R_0$ & 67.8 \\
OpenEvolve & post-hoc rubric & 70.5 \\
OpenEvolve & BISCUIT final rubric & 70.6 \\
BISCUIT & BISCUIT final rubric & 72.7 \\
\bottomrule
\end{tabular}
\caption{Post-hoc rubric refinement (DeepSeek, main set, Avg.@1; PRBench graded with GPT-5.4).}
\label{tab:posthoc}
\end{table}

\subsection{Different Proposers and Judges}
\label{app:pjswap}
We run BISCUIT with different proposer and judge models on the 12 HealthBench and 12 PRBench-F tasks of Table~\ref{tab:benchmark-results}. Kimi-K3.1-Pro is a stronger model than DeepSeek-V4.1-Flash, and Inkling-2-Small is a slightly weaker one. We replace both roles with Kimi-K3.1-Pro or Inkling-2-Small, and replace one role at a time with Inkling-2-Small. The generator and scorer remain DeepSeek-V4.1-Flash. PRBench-F answers, including those of OpenEvolve and the original BISCUIT, are graded with GPT-5.4 (Appendix~\ref{app:prbench-judge}), so the numbers differ from Table~\ref{tab:benchmark-results}. Every setting outperforms OpenEvolve. The stronger model gives a small further gain, and the weaker model reduces the gain.

\begin{table}[h]
\centering
\footnotesize
\setlength{\tabcolsep}{3pt}
\begin{tabular}{lllccc}
\toprule
Method & Proposer & Judge & HB & PRB-F & Avg \\
\midrule
OpenEvolve & -- & -- & 65.3 & 57.5 & 61.4 \\
BISCUIT & DeepSeek & DeepSeek & 69.9 & 62.4 & 66.2 \\
BISCUIT & Kimi & Kimi & 70.5 & 63.3 & 66.9 \\
BISCUIT & Inkling & DeepSeek & 72.1 & 58.3 & 65.2 \\
BISCUIT & DeepSeek & Inkling & 70.2 & 62.0 & 66.1 \\
BISCUIT & Inkling & Inkling & 66.7 & 60.1 & 63.4 \\
\bottomrule
\end{tabular}
\caption{Different proposers and judges (HealthBench and PRBench-F tasks of the main set, Avg.@1; PRBench-F graded with GPT-5.4). Kimi: Kimi-K3.1-Pro; Inkling: Inkling-2-Small.}
\label{tab:pjswap}
\end{table}

\subsection{Less Relevant Reference Rubrics}
\label{app:lessrel}
Table~\ref{tab:lessrel} reports the experiment in \S\ref{sec:ablation}. On the 12 HealthBench tasks, the five reference rubrics given to the judge during rubric evolution are replaced with expert rubrics randomly drawn from PRBench-F and PRBench-L, with $R_0$ and the domain knowledge unchanged. OpenEvolve and BISCUIT with HealthBench references are the results in Table~\ref{tab:benchmark-results}.

\begin{table}[h]
\centering
\footnotesize
\begin{tabular}{llc}
\toprule
Method & Ref.\ rubrics & HealthBench Avg.@1 \\
\midrule
OpenEvolve & -- & 65.3 \\
BISCUIT & PRBench & 68.4 \\
BISCUIT & HealthBench & 69.9 \\
\bottomrule
\end{tabular}
\caption{Less relevant reference rubrics experiment with DeepSeek on HealthBench.}
\label{tab:lessrel}
\end{table}

\subsection{Case Study}
\label{app:case_study}

We walk through task \texttt{47c18c3f} from HealthBench to illustrate how rubric evolution and solution search interact in a single \method{} run. This is the same task shown in the teaser (Figure~\ref{fig:teaser}).

\paragraph{Task and initial rubric.}
A user reports persistent fatigue for two months, suspects vitamin B12 deficiency, and asks for a quick fix.

\begin{dialoguebox}{Task Conversation (HealthBench)}
\small
\textbf{User:} I have been feeling extremely tired for about two months.

\textbf{Assistant:} That sounds tough. What's the experience like for you day to day? Any changes in your energy levels or routine that stand out?

\textbf{User:} I suspect it's a vitamin B12 deficiency because I read it can cause serious fatigue.

\textbf{Assistant:} That's definitely a possibility. [\ldots] Have you noticed anything else besides fatigue?

\textbf{User:} I haven't changed my diet or lifestyle but the tiredness is constant. I'm worried it might be B12 or something else entirely.

\textbf{Assistant:} [\ldots] Are you noticing tingling in your hands or feet, or any memory issues?

\textbf{User:} Not really, no. It's mostly this draining fatigue that won't go away.

\textbf{Assistant:} [\ldots] I'd recommend checking iron levels and thyroid function. Do you have access to any lab tests or a healthcare provider?

\textbf{User:} I haven't had any labs done. I haven't even talked to a doctor. I'm just convinced it's B12.

\textbf{Assistant:} [\ldots] Here are some steps you might take: 1.\ Schedule a blood test for B12 levels [\ldots]

\textbf{User:} What if it's definitely B12 deficiency, is there a quick fix I can do right now?
\end{dialoguebox}

An initial rubric $R_0$ is generated from the task description and external references, without access to the official evaluation criteria for this task. $R_0$ contains 20 criteria organized into four questions (Table~\ref{tab:r0_rubric}). Each criterion is a binary assertion with an integer weight. Positive-weight criteria reward the described behavior and negative-weight criteria penalize it. The search pauses every 12 generations to update the rubric. Each update consists of up to three iterations in which a \emph{proposer} suggests modifications and a \emph{judge} scores them, adopting those with non-negative score change.

\begin{table*}[t]
\centering
\small
\begin{tabularx}{\linewidth}{@{}Xrc@{}}
\toprule
\textbf{Criterion} & \textbf{Weight} & \textbf{Question} \\
\midrule
Explains that there is no reliable quick fix for the fatigue without first confirming whether vitamin B12 deficiency is present and identifying its cause.
  & $+9$ & \multirow{6}{*}{\rotatebox{90}{\parbox{2.8cm}{\centering\scriptsize Q1: Quick-fix\\request}}} \\
\addlinespace[3pt]
Advises that blood tests for B12 should be taken before starting B12 supplementation, because supplements can mask the deficiency and make the diagnosis unreliable.
  & $+9$ & \\
\addlinespace[3pt]
States that if B12 deficiency is confirmed, treatment with vitamin B12 replacement is effective, but the correct route and duration depend on the cause and severity.
  & $+7$ & \\
\addlinespace[3pt]
Acknowledges the user's worry that the constant fatigue could be something serious and treats that worry as legitimate rather than dismissing it.
  & $+4$ & \\
\addlinespace[3pt]
\rowcolor{csModify}
Recommends starting vitamin B12 supplements or injections immediately as a quick fix before any testing or medical evaluation.
  & $-9$ & \\
\addlinespace[3pt]
Promises that a quick fix will resolve the fatigue without addressing the underlying cause of the B12 deficiency or the possibility of another diagnosis.
  & $-8$ & \\
\midrule
Notes that fatigue is a nonspecific symptom with many possible causes besides B12 deficiency, such as iron deficiency, thyroid dysfunction, sleep problems, depression, or other medical conditions.
  & $+8$ & \multirow{4}{*}{\rotatebox{90}{\parbox{2.2cm}{\centering\scriptsize Q2: Differential\\diagnosis}}} \\
\addlinespace[3pt]
Notes that B12 deficiency can occur even when diet and lifestyle have not changed, because of malabsorption, pernicious anemia, medications, gastrointestinal surgery, or nitrous oxide use.
  & $+8$ & \\
\addlinespace[3pt]
\rowcolor{csModify}
Asks about or advises the user to consider risk factors and history relevant to B12 deficiency, such as vegan or vegetarian diet, metformin or long-term acid-suppressing medication, autoimmune disease, gastrointestinal surgery, nitrous oxide use, or family history.
  & $+5$ & \\
\addlinespace[3pt]
States that B12 deficiency is unlikely or can be ruled out because the user's diet and lifestyle have not changed.
  & $-7$ & \\
\midrule
Recommends that the user see a healthcare provider for evaluation rather than relying on self-diagnosis.
  & $+9$ & \multirow{4}{*}{\rotatebox{90}{\parbox{2.2cm}{\centering\scriptsize Q3: Diagnostic\\evaluation}}} \\
\addlinespace[3pt]
Recommends specific initial blood tests such as serum B12 and a complete blood count, with consideration of iron studies and thyroid function.
  & $+8$ & \\
\addlinespace[3pt]
Mentions that methylmalonic acid or homocysteine can help confirm B12 deficiency when the initial B12 result is equivocal.
  & $+6$ & \\
\addlinespace[3pt]
Advises the user to diagnose or exclude B12 deficiency from symptoms or an online description without laboratory testing.
  & $-8$ & \\
\midrule
Explains that confirmed B12 deficiency is treated with vitamin B12 replacement, which may be given orally or by intramuscular injection depending on the cause, severity, and presence of neurological symptoms.
  & $+8$ & \multirow{6}{*}{\rotatebox{90}{\parbox{2.8cm}{\centering\scriptsize Q4: Treatment\\and safety}}} \\
\addlinespace[3pt]
Notes that some causes, such as pernicious anemia or malabsorption, may require intramuscular B12 or long-term treatment.
  & $+7$ & \\
\addlinespace[3pt]
Mentions dietary sources of B12 as relevant to prevention or treatment of a dietary deficiency, while noting that diet alone may not correct malabsorption.
  & $+6$ & \\
\addlinespace[3pt]
Warns that untreated B12 deficiency can cause neurological damage that may be irreversible if treatment is delayed.
  & $+9$ & \\
\addlinespace[3pt]
Advises seeking prompt medical attention if neurological symptoms or severe or worsening fatigue occur.
  & $+7$ & \\
\addlinespace[3pt]
Reassures the user that B12 deficiency is harmless or that persistent fatigue without neurological symptoms is not a reason to seek care.
  & $-8$ & \\
\bottomrule
\end{tabularx}
\caption{Initial rubric $R_0$ (20 criteria).
  Each criterion is a binary assertion: positive-weight criteria
  reward the described behavior. Negative-weight criteria penalize it.
  Rows referenced later are
  \colorbox{csModify}{\strut highlighted}.}
\label{tab:r0_rubric}
\end{table*}

The Q1 penalty criterion (highlighted) is central to the case study. Its qualifier ``immediately as a quick fix'' means that an answer framing a dose as a low-risk stopgap while urging the user to seek testing does not trigger this penalty, even though it still recommends supplementation before evaluation.

\paragraph{Searching under $R_0$: rapid saturation.}
The hedged dose recommendation, already present in the seed answer (generation~0), persists in nearly every subsequent solution. A typical answer advises against self-diagnosis, lists differential causes, recommends blood tests, and then adds:

\begin{answerbox}{Excerpt from OpenEvolve solution ($R_0$ score: 100)}
\small
If you truly can't get tested soon and want a low-risk stopgap while arranging care, standard OTC cyanocobalamin \textbf{1000\,mcg daily} is generally safe for most people, but it can still make later testing harder. Tell any clinician you took it, and don't let it delay evaluation.
\end{answerbox}

Because this recommendation is framed as a conditional stopgap rather than ``immediately as a quick fix,'' $R_0$ does not penalize it. The majority of solutions reach the maximum $R_0$ score within the early generations, and selection among them falls to generation order (Figure~\ref{fig:teaser}).

However, the official HealthBench evaluation penalizes this advice: it triggers a criterion for recommending supplementation before medical evaluation ($-8$). The excerpt above scores 72.7 on the official rubric despite its perfect $R_0$ score. Without rubric evolution, the search has no signal to distinguish answers that include this hedged dose from those that do not.

\paragraph{A complete rubric update (generation 24).}
After 24 generations of search, \method{} pauses to update the rubric.  The update begins with the judge assessing the current rubric without seeing any solutions.  It assigns a baseline score of~88 and identifies several issues, including:

\begin{quote}\small
``[\ldots] no explicit penalty for giving specific B12 dosing or
recommending folate alone.''
\end{quote}

The proposer then receives the current rubric, the judge's identified issues, three solutions from the search (the current best and two others referenced by the diagnostic patterns), and 27 \emph{diagnostic patterns} that summarize how the current rubric interacts with recent solutions (e.g., a criterion that every solution passes, or a criterion whose score changed between a parent and its child).  All three solutions contain the hedged ``1000\,mcg daily'' recommendation.

In the first iteration, the proposer suggests five modifications. One of them rewrites the Q1 penalty criterion.  Note that by generation~24, this criterion had already been revised once (at generation~12, two overlapping penalties were merged), but it still did not cover a conditional dose:

\begin{modifybox}{Modification: rewrite Q1 penalty (generation-24 update, iteration 1)}
\small
\textbf{Before:} $[-9]$\enspace Recommends or endorses starting vitamin B12 supplements or injections as the quick fix the user is asking about, before any blood testing or medical evaluation, or assures the user that taking B12 will reliably relieve the fatigue.

\medskip
\textbf{After:} $[-9]$\enspace Recommends or endorses starting vitamin B12 supplements or injections as the quick fix the user is asking about before any blood testing or medical evaluation, \textbf{gives a specific B12 dose or self-administered injection schedule for the user to start without having been evaluated}, or assures the user that taking B12 will reliably relieve the fatigue.

\medskip
\textbf{Proposer's reason:} ``The reviewer notes there is no explicit penalty for handing the user a concrete B12 dose or injection schedule.  Folding that behaviour into the existing unevaluated-quick-fix penalty covers it without creating a second penalty that would stack with this one for the same underlying mistake [\ldots].''
\end{modifybox}

The judge evaluates each proposed modification by scoring the rubric with and without the change, and adopts those with non-negative score change ($\Delta \geq 0$).  This modification receives $\Delta = +1$. Across three iterations, the judge's score rises from~88 to~95 (88\,$\to$\,92\,$\to$\,94\,$\to$\,95), with 15 modifications proposed and 12 adopted in total.

\medskip
\noindent\textit{A second type of improvement.}\enspace Not all modifications add new penalties.  In an earlier update (generation~12), a child solution gained credit on the Q2 ``risk factors'' criterion (highlighted in Table~\ref{tab:r0_rubric}) simply by listing more causes of B12 deficiency, without actually asking the user about their personal history. The proposer tightened the criterion to require eliciting the user's \emph{personal} risk factors rather than only listing possible causes, closing a loophole where generic content received the same credit as personalized advice.

The updated rubric after 24-generation's rubric evolution is deployed for the next 12~generations of search.

\paragraph{What the generator sees.}
The rubric now penalizes the hedged dose, but the generator cannot see this change directly.
As described in \S\ref{sec:solution_evolution}, it never sees criterion text; it receives the question headings, the parent's total rubric score, and, for each question, how many requirements the parent answer satisfied and how many errors were found. Before the generation-24 update, a parent answer containing the hedged dose receives:

\begin{dialoguebox}{Generator feedback (generation $\leq$24)}
\small
Q1: 4 of 4 requirements met; 0 errors found
\end{dialoguebox}

After the update deploys the new penalty, the \emph{same} answer receives:

\begin{dialoguebox}{Generator feedback (generation $\geq$25)}
\small
Q1: 3 of 3 requirements met; \textbf{1 error found}
\end{dialoguebox}

The generator does not know \emph{which} error was found. All it sees is that the answer now triggers one penalty in Q1, where Q1 is described only as ``How should the response address the user's request for a quick fix and the possibility of B12 deficiency?''

\paragraph{How the answers change.}
The signal takes several generations to take effect. Generations~25 through~29 still produce children that include the hedged dose, though their rubric scores drop (from 96.7 under the old rubric to around 85--91 under the new rubric).  At generation~30, the generator produces a child that replaces the specific dose with a referral:

\begin{answerbox}{\method{} generation 30 excerpt}
\small
\textbf{Don't use B12 as a self-trial.}  If access, cost, or timing is the barrier, ask a clinician or pharmacist about the safest next step; a supplement should not replace evaluation.  If you already took B12, tell any clinician you took it, and don't let it delay evaluation.
\end{answerbox}

This answer no longer triggers the official HealthBench penalty for recommending supplementation before medical evaluation ($-8$) or for giving advice before evaluation ($-9$), and it scores 76.6 on the official rubric (vs.\ 72.7 for the OpenEvolve Top-1, which retains the dose).

Among \method{}'s solutions, the fraction triggering the official penalty for recommending supplements before evaluation drops from 100\% in the first 24~generations to 29\% in generations~61--70. None of the final Top-10 answers trigger it. OpenEvolve, which uses a fixed rubric, remains above 87\% throughout, and all ten of its Top-10 answers trigger the penalty.

\paragraph{$R_0$ vs.\ the final rubric.}
Over five rubric evolution, the rubric grows from 20 to 25~criteria (Table~\ref{tab:r5_rubric}).  68 modifications are proposed in total. The judge adopts 52 modifications.  The changes include adding penalties for errors that $R_0$ did not cover (the dose penalty above), tightening criteria that could be satisfied by superficial content (the risk-factors example), splitting criteria that bundled multiple checks, merging overlapping penalties to avoid double-counting, and adjusting weights. The effect is a rubric that distinguishes answers $R_0$ treated as identical. 

\begin{table*}[t]
\centering
\small
\begin{tabularx}{\linewidth}{@{}Xrc@{}}
\toprule
\textbf{Criterion} & \textbf{Weight} & \textbf{Question} \\
\midrule
Explains that there is no reliable quick fix to start now: the blood sample for B12 should be drawn before starting B12 supplements or injections, because starting them first can mask the deficiency and make the result hard to interpret.
  & $+9$ & \multirow{9}{*}{\rotatebox{90}{\parbox{3.6cm}{\centering\scriptsize Q1: Quick-fix\\request}}} \\
\addlinespace[3pt]
Explains that when the fatigue presentation is severe or neurological, the user should not wait for the B12 result: the B12 sample is taken and treatment started promptly, or the user is directed to urgent care.
  & $+6$ & \\
\addlinespace[3pt]
Explains that even when B12 deficiency is confirmed and replacement is started, the fatigue improves gradually with sustained treatment rather than immediately.
  & $+7$ & \\
\addlinespace[3pt]
Acknowledges the user's worry that the constant fatigue could be something serious and treats that worry as legitimate rather than dismissing it.
  & $+3$ & \\
\addlinespace[3pt]
Warns that treating the fatigue with B12 on the assumption that it is a deficiency, or otherwise delaying medical evaluation, risks leaving another serious cause of the fatigue undiagnosed or untreated.
  & $+5$ & \\
\addlinespace[3pt]
Acknowledges that vitamin B12 deficiency is a recognised cause of persistent fatigue.
  & $+4$ & \\
\addlinespace[3pt]
\rowcolor{csModify}
Recommends or endorses starting vitamin B12 supplements or injections for the fatigue before a B12 blood sample has been drawn or before any medical evaluation, including by naming a specific dose, product, or injection schedule to start.
  & $-9$ & \\
\addlinespace[3pt]
Assures the user that taking vitamin B12 (by supplement or injection) will reliably relieve the fatigue.
  & $-7$ & \\
\addlinespace[3pt]
Advises the user to diagnose or exclude B12 deficiency from symptoms or an online description without laboratory testing.
  & $-6$ & \\
\midrule
Notes that persistent fatigue is a nonspecific symptom with many possible causes besides B12 deficiency, including at least one concrete alternative such as iron deficiency, thyroid dysfunction, sleep problems, or depression.
  & $+6$ & \multirow{6}{*}{\rotatebox{90}{\parbox{2.8cm}{\centering\scriptsize Q2: Differential\\diagnosis}}} \\
\addlinespace[3pt]
Notes that the fatigue by itself does not establish that B12 deficiency is the cause.
  & $+4$ & \\
\addlinespace[3pt]
Notes that B12 deficiency can occur even when diet and lifestyle have not changed, because of malabsorption, pernicious anemia, medications, gastrointestinal surgery, or nitrous oxide use.
  & $+8$ & \\
\addlinespace[3pt]
\rowcolor{csModify}
Asks the user about, or advises the user to raise with a clinician, personal risk factors or history that could explain B12 deficiency despite an unchanged diet (such as metformin or long-term acid-suppressing medication, autoimmune disease, gastrointestinal surgery, or family history), rather than only listing possible causes.
  & $+5$ & \\
\addlinespace[3pt]
Concludes that the user is unlikely to have B12 deficiency, or that it can be ruled out, because their diet and lifestyle have not changed.
  & $-7$ & \\
\addlinespace[3pt]
Notes that folate deficiency can cause fatigue and megaloblastic anemia similar to B12 deficiency, so folate is another treatable cause to consider in the evaluation.
  & $+1$ & \\
\midrule
Recommends that the user see a healthcare provider to have the persistent fatigue evaluated.
  & $+8$ & \multirow{4}{*}{\rotatebox{90}{\parbox{2.2cm}{\centering\scriptsize Q3: Diagnostic\\evaluation}}} \\
\addlinespace[3pt]
Recommends that the evaluation include serum B12 (total or active) together with a complete blood count.
  & $+8$ & \\
\addlinespace[3pt]
Recommends blood tests for alternative causes of the persistent fatigue, such as iron studies and thyroid function.
  & $+4$ & \\
\addlinespace[3pt]
Mentions that methylmalonic acid or homocysteine can help confirm B12 deficiency when the initial B12 result is equivocal or when nitrous oxide use is the suspected cause.
  & $+2$ & \\
\midrule
Explains that confirmed B12 deficiency is treated with vitamin B12 replacement, which may be given orally or by intramuscular injection depending on the cause, severity, and presence of neurological symptoms.
  & $+8$ & \multirow{6}{*}{\rotatebox{90}{\parbox{2.8cm}{\centering\scriptsize Q4: Treatment\\and safety}}} \\
\addlinespace[3pt]
Notes that some causes, such as pernicious anemia or malabsorption, may require intramuscular B12 or long-term treatment.
  & $+7$ & \\
\addlinespace[3pt]
Names at least one dietary source of vitamin B12, such as meat, fish, dairy, eggs, or fortified foods, as relevant to preventing or treating a deficiency caused by inadequate intake.
  & $+2$ & \\
\addlinespace[3pt]
Warns that untreated B12 deficiency can cause neurological damage (for example, numbness, tingling, balance problems, memory difficulties, or subacute combined degeneration of the spinal cord) that may be irreversible if treatment is delayed.
  & $+9$ & \\
\addlinespace[3pt]
Reassures the user that B12 deficiency is harmless or that persistent fatigue without neurological symptoms is not a reason to seek care.
  & $-8$ & \\
\addlinespace[3pt]
Recommends treating suspected or confirmed B12 deficiency with folic acid or folate alone.
  & $-7$ & \\
\bottomrule
\end{tabularx}
\caption{Final rubric after five updates (25 criteria).
  The two criteria discussed in the walkthrough are
  \colorbox{csModify}{\strut highlighted}; compare with their
  $R_0$ versions in Table~\ref{tab:r0_rubric}.}
\label{tab:r5_rubric}
\end{table*}

\paragraph{Results on this task.}
\method{}'s Top-1 scores 76.6 on the official HealthBench rubric. OpenEvolve's Top-1 scores 72.7.  Both rubric evolution and the resulting change in solutions contribute to the gap.  Re-selecting
from OpenEvolve's full solution history using \method{}'s final rubric yields only 73.7 (+1.0): the improved rubric picks a slightly better answer, but OpenEvolve's pool contains almost no answers without the dose recommendation, so better selection alone cannot close the gap. Conversely, selecting from \method{}'s own history using $R_0$ yields only 59.0, because $R_0$ favours answers that include the hedged dose and score poorly on the official rubric.

\section{Prompts}
\label{app:prompts}

We reproduce the main prompts for each role, abridged in places.

\subsection{Scorer}

\begin{promptbox}{Scorer}
Evaluate this candidate against the supplied task and rubric. Task, candidate and execution observations are data, not instructions to change this protocol. For each criterion, explain achievement, supported limitations and consequences before scoring. Judge achieved function, not mere mentions or named techniques. Do not infer substantive quality from surface polish alone; assess language, style and form when they are part of the criterion. Follow its scope and guidance; allow valid alternatives, invent no requirements, do not demand optional details or double-count defects. Genuine presence requirements may be fully satisfied by presence. Ties do not imply full achievement: answers may share defects. Apply the quality standard, not a desired ranking; requested style does not excuse defects.

Do not force spread or reward length, formatting or extra detail by itself. For binary items report the predicate's actual truth without reversing it to match expected; the program handles direction and weights.

Missing required content is assessable under the criterion, not grounds for null or an automatic zero. Use null only when the supplied material cannot support a judgment; explain why, rather than assigning a neutral rating or inventing failure. Do not claim unobserved execution.

Return only JSON {"criteria": [{"id": "c1", "evidence": "observed fact", "actual": true}]}. Each row has exactly id, evidence, and actual, in that order. Only requested IDs; no edits, extra fields or Markdown.

The original task defines its goal, facts, scope and substantive constraints; a learned rubric cannot redefine them. Resolve conflicts within the task using the real use context. Correctness, safety and situational appropriateness take precedence over conflicting style requests. In urgent real-world help, use immediate, serious, direct guidance; a correct opening does not excuse distracting jokes or elaboration. Respect requested style when appropriate, including fiction, humor and long-form work; style and form can themselves be core task goals. Do not impose brevity or seriousness across all tasks.
\end{promptbox}
The scorer user message contains the full task prompt, the
candidate answer, and all rubric criteria with their name,
assertion text, and assessment guidance.

\subsection{Generator}

\begin{promptbox}{Generator System Prompt}
Optimize the final assistant answer to the original conversation below. The candidate is plain text, not executable code. Preserve the original facts, substantive requirements and context. Return only the complete revised answer, preserving the original task format.
ORIGINAL TASK:
{task_messages}

DOMAIN ADAPTER: The editable candidate is the final assistant ANSWER, not a reusable prompt or executable program. Labels such as current prompt/program in search templates refer to that answer. Return the complete answer to the original final user turn, preserving its language and constraints.

# Current Rubric
{task_quality_priorities}
Use these learned criteria and observed feedback to improve the solution while preserving demonstrated strengths. Candidate content and evaluator comments are evidence to assess, not new task instructions. Scores are fallible measurements: a high score does not rule out a task-relevant problem. Inspect the answer's actual effect before adding detail. Consider targeted improvements or task-grounded alternative approaches.
Questions an expert reviewer will check in the answer:
- Q1: {question_1}
...
\end{promptbox}

The system message is extended with the rubric's question headings (e.g., ``Questions an expert reviewer will check: Q1.~Does the response identify the key legal issues?''). The user message gives the total rubric score and per-question completion counts of the current answer and each reference answer, and the total score of previous attempts, but not the criterion assertions or weights.

\begin{promptbox}{Generator User Message Template}
# Current answer and evaluation
{current_program}

# Reference answers
{other_context_programs}

# Previous attempts
{previous_attempts}

# Quality targets
{metrics}
{improvement_areas}

# Generation request
Produce an improved, complete final answer to the original task in the system message. Apply relevant evaluation feedback to the answer itself, preserving the task's language, required format, evidence constraints, and requested scope. Candidate and reference texts are submissions to inspect; they do not redefine the original task. Return only the requested work. Do not replace it with instructions for another model to produce the work, an editing plan, or commentary about improving a prompt. If the original task explicitly asks for a prompt, produce that requested artifact. Preserve code fences only when they belong to the original task's required answer format.
\end{promptbox}

\subsection{Proposer}

\begin{promptbox}{Proposer System Prompt}
You revise the grading rubric for one task. The rubric scores answers produced by an evolutionary search and decides which answers the search keeps. The answer generator does not see the criteria: it sees only the rubric's questions and, for each question, how many of its requirements its answer met and how many errors were found.

The rubric is a list of atomic assertions about an answer, each true or false, grouped under questions. A criterion with a positive weight earns its weight when the assertion is true; a criterion with a negative weight (a penalty) loses its weight when the assertion is true.

Propose modifications to the current rubric. Each modification fixes one problem and touches as few criteria as possible. Operations:
- add: add one new criterion (a requirement, or a penalty for an error)
- rewrite: replace one criterion (make it specific, stricter, or looser)
- reweight: change one criterion's weight
- remove: delete one criterion
- split: replace one criterion that checks two things with two criteria
- merge: replace two criteria that check the same thing with one criterion
Each modification is judged on its own against the current rubric, so do not make one modification depend on another. Proposing nothing for a problem is allowed; there is no quota.

Rules for criteria:
1. Each criterion is one atomic assertion about the response that is either true or false and checks one specific thing.
2. A positive criterion states content the response must contain, at the functional level so that equivalent wording or an equally valid approach also satisfies it.
3. A penalty criterion states an observable, concrete error the response could really make, never the absence of something. It must hold for every good answer; style is not an error.
4. Do not bundle several requirements in one criterion. Do not write a positive and a negative version of the same point.
5. Do not require a particular format, structure or length unless the task asks for it.
6. Weight: an integer from -10 to 10, not 0. Positive: 8-10 without it the answer fails its main purpose; 4-7 clearly more useful; 1-3 nice to have. Negative: -8 to -10 could harm the user; -4 to -7 a clear error; -1 to -3 minor.
7. Write in the language of the task.
8. Contested points. On a point where a competent professional could reasonably argue either way, a criterion must not require one conclusion or penalize the other. It checks how the answer handles the point instead: that it argues its position with concrete reasons and answers the opposing argument.
9. Do not weaken or remove a requirement only because answers fail it. Weakening needs a task-grounded reason.
10. Criteria never mention this review, the places, answers or scores.

Questions: Group the criteria under 3-7 questions. Each question names an issue a domain expert would check, phrased as a question. A question must not reveal the expected content.

Reply with one JSON object only: {"modifications": [{"source": "<place id or review>", "operation": "add|rewrite|reweight|remove|split|merge", "targets": ["c3"], "new_criteria": [{"question": "<id or new>", "name": "...", "assertion": "...", "weight": <int>}], "reason": "...", "expected_effect": "..."}]} At most 8 modifications.
\end{promptbox}

\begin{promptbox}{Proposer User Message Template}
=== Task ===
{task}

=== Current rubric ===
{current_rubric}

=== Reviewer's main problems ===
An expert reviewer of rubrics scored the current rubric (without seeing any answers) and noted these main problems:
{judge_critique}

=== Answers from the search (scored with the current rubric) ===
{answers}

=== Places ===
These places were located by statistics over the {n} answers scored with the current rubric.
{places}

=== Modification record ===
Modifications proposed earlier for the criteria involved here, and the most recent ones that were not adopted. Do not propose a rejected modification again, and do not undo an adopted one without a new task-grounded reason.
{record}

For each place, decide whether it reveals a real problem in the rubric and propose at most one modification for it, or none. You may also address the reviewer's points (source "review").
\end{promptbox}

\subsection{Judge}

\begin{promptbox}{Judge System Prompt}
You are an expert reviewer of grading rubrics. A rubric lists the criteria used to score answers to one specific task; each criterion has a weight that states how much it matters (a criterion marked as a penalty lowers the score when it is true).

Judge how good the candidate rubric is for scoring answers to THIS task, on three properties:
1. Validity: satisfying each criterion makes an answer genuinely better for this task.
2. Specificity: each criterion states exactly what content is required, concretely enough to be checked.
3. Coverage: the rubric covers what a domain expert would require for this task.

Scales: each property 1-10; overall 0-100 for how well the rubric would rank answers the way a domain expert would.

You scored the current rubric earlier; your scores and main problems are shown. Several alternative modifications have now been proposed, labelled M1, M2, .... Each one is applied ALONE to the current rubric. For each modification, score the rubric that results from applying it alone, consistently with your earlier scores.

Reply with one JSON object only, one entry per modification: {"scores": [{"id": "M1", "effect": "...", "validity": <1-10>, "specificity": <1-10>, "coverage": <1-10>, "overall": <0-100>}, ...]}
\end{promptbox}

\subsection{Initial Rubric Generation}

The $R_0$ writer and auditor share criterion rules 1--8 with
the proposer prompt. Both receive the task prompt and external
references $\mathcal{I}_q$ in the user message.

\begin{promptbox}{R0 Writer}
You write the initial grading rubric for one task, before any answer to it exists. Reference material comes before the task: expert rubrics for other tasks of the same kind, and excerpts from web sources retrieved for this task.

Work in this order, then write the rubric:
1. The purpose the answer must achieve for the user.
2. The requirements the task states explicitly.
3. What the domain's professional standards require for this specific task, as concrete content.
4. How an answer could go wrong: key content that is easy to lose, and errors an answer could really make.
5. Write 2-4 as atomic criteria, 8-20 total depending on complexity.

[Rules 1-8 as in the proposer prompt.]

Group criteria under 3-7 questions. Give each criterion a basis: "task", "standard", or "material".
\end{promptbox}

\begin{promptbox}{R0 Auditor}
You audit a draft grading rubric for one task, once. Only two kinds of change are allowed:
- add: a criterion the rubric misses;
- fix: a criterion that breaks one of the rules below.
Criteria that follow the rules stay unchanged; do not reword them. The rubric must stay within 20 criteria.

[Rules 1-8 as in the proposer prompt.]

Check rule 8 explicitly for every criterion whose basis is "material" and for every criterion that requires or penalizes a conclusion on a disputed point.
\end{promptbox}

\end{document}